\documentclass{article}

\PassOptionsToPackage{numbers, compress}{natbib}

 \usepackage[main, final]{neurips_2026}

\usepackage[utf8]{inputenc} %
\usepackage[T1]{fontenc}    %
\usepackage{hyperref}       %
\usepackage{url}            %
\usepackage{booktabs}       %
\usepackage{amsfonts}       %
\usepackage{nicefrac}       %
\usepackage{microtype}      %
\usepackage{bbm}
\usepackage{xspace}
\usepackage{graphicx}
\usepackage[font=small,labelfont=bf]{caption}

\title{Towards Self-Supervised, Generalizable and Decomposable 4D Driving Scene Reconstruction}

\usepackage{amsmath}
\usepackage{amssymb}
\usepackage[dvipsnames, table]{xcolor}
\definecolor{lightgreen}{RGB}{234, 245, 234}

\usepackage{threeparttable}
\usepackage{tabularx}
\usepackage{array,multirow}

\usepackage{amsfonts,amsthm}
\usepackage{dsfont}
\usepackage{wrapfig}

\usepackage{soul}%
\usepackage{placeins}

\newcommand{\methodname}{\textit{STRIDE}\xspace}

\author{
  James Tu$^{1,2}$\thanks{Equal contribution.\quad $^\dagger$ Work done at Waabi.}\quad Anqi Joyce Yang$^{1,2\ast}$ \\ \textbf{Jingkang Wang}\footnote{} \quad \textbf{Siva Manivasagam}$^{1,2}$ \textbf{Raquel Urtasun}$^{1,2}$\\
	Waabi$^{1}$ \quad University of Toronto$^{2}$ \\
  {\tt\footnotesize{\{jtu, jyang, siva, urtasun\}@waabi.ai}}
}

\begin{document}

\maketitle

\begin{abstract}
    Reconstructing high-fidelity and controllable digital twins from multi-modal sensory observations is a fundamental problem in physical AI applications.
    While existing per-scene optimization methods handle dynamic driving scenes well,
    they are slow to optimize, have artifacts at novel viewpoints, and require costly manual annotations for decomposing the scene into controllable instances. %
    Self-supervised generalizable reconstruction methods enable faster and more scalable reconstructions by learning from large datasets, but existing approaches do not fully leverage multi-modal inputs (\textit{e.g.}, camera and LiDAR) and lack decomposition capabilities.
    To address these limitations, we propose \methodname, a self-supervised, generalizable and decomposable 4D driving scene reconstruction method.
    By processing multi-modal sensory inputs in a common 3D space with a Point-Transformer, \methodname efficiently discovers spatio-temporal correspondences necessary for accurate flow prediction.
    By incorporating latent instance tokens, \methodname is the first to perform feed-forward reconstruction and learnable decomposition without manual annotations.
    Experiments on public driving datasets show \methodname achieves state-of-the-art performance on recovering geometry, appearance, and 3D flow.
    Moreover, we demonstrate how learned decompositions can enable dynamic instance manipulation and controllable simulation. Project website is at \url{https://waabi.ai/stride/}.
\end{abstract}
\section{Introduction}

Reconstructing dynamic 3D scenes from sensor data is a fundamental task in
physical AI domains such as self-driving and robotics. It enables creating
high-fidelity digital replicas of the physical world
that support realistic and diverse simulation for validating and training
autonomous systems.
To be useful,
 a 4D reconstruction method should accurately capture scene geometry and
dynamics, effectively integrate multi-modal sensor data (\textit{e.g.}, camera
and LiDAR), generate and render scene representations efficiently,
and produce decomposable representations for downstream editing.

Recently, 3D Gaussian Splatting (3DGS)~\cite{3dgs} has emerged as an
effective representation, offering real-time rendering and high-quality novel
view synthesis by modeling scenes as a set of learnable Gaussian primitives.
Building on 3DGS, existing
methods~\cite{zhou2024drivinggaussian,khan2024autosplat,hess2024splatad} have
enabled
reconstruction of dynamic driving scenes by decomposing them into a static
background and a set of dynamic actors using human annotations such as 3D
tracklets or segmentation masks.
While achieving impressive results, these methods
optimize a separate set of Gaussian primitives for each individual scene, which
is time-consuming.
 As a result, they tend to memorize the input views rather than learning the
 underlying scene structure, leading to artifacts under novel viewpoints.
Moreover, their reliance on costly
annotations for separating static and dynamic elements restricts scaling to
unlabeled data.

To address these limitations, \textit{generalizable}
reconstruction~\cite{chen2024mvsplat,wang2025vggt,lu2026drivingrecon,yang2025storm,wang2025flux4d}
is an alternative paradigm where
a neural network is trained across a large dataset of dynamic scenes to predict
Gaussian primitives directly from raw sensor inputs.
This approach produces
robust %
representations under
viewpoint extrapolation~\cite{chen2025g3r,wang2025flux4d} and imperfect
calibration~\cite{li2025rig3r,ye2025yonosplat}.
It also enables efficient
reconstruction, since inference typically is
 only a single network pass.
By leveraging \textit{self-supervised} learning, recent works
\cite{wang2025flux4d,yang2025storm}  bypass the need for dense 4D annotations,
 enabling scaling to
unlabeled data. However, existing methods remain limited in
the sensor modalities they can exploit.
Camera-only approaches such as STORM~\cite{yang2025storm} and
DrivingRecon~\cite{lu2026drivingrecon} do not leverage input LiDAR data,
and reason in 2D image space where perspective distortion complicates geometry
and motion modeling.
Conversely, the LiDAR-centric Flux4D~\cite{wang2025flux4d} reasons in 3D to
achieve strong geometric fidelity,
but the inherent sparsity of LiDAR-dependent Gaussian initialization leaves
distant regions under-represented.
Additionally, existing methods are limited by their architectural designs.
Convolutional backbones~\cite{wang2025flux4d,lu2026drivingrecon} suffer from
limited receptive fields that cannot capture object motion across sparse frames.
Conversely, fully-connected transformers~\cite{yang2025storm} perform
inefficient
global attention
for scene reasoning.

Beyond sensor modality and architectural design, achieving \emph{decomposable}
scene representations remains a major challenge for 4D reconstruction of dynamic
scenes. Many downstream applications, such as scene editing and controllable
simulation, require the dynamic scene to be parsed into distinct object
instances rather than
an unstructured set of Gaussian primitives~\cite{ost2021neural}. Recent
self-supervised methods~\cite{mao2025unire,su2025dialgs,lindstrom2025idsplat}
have shown that instance-level decomposition can emerge without explicit labels,
but they rely on initializations from pre-trained 2D instance segmentation
models and per-scene optimization with scene-specific
regularization~\cite{su2025dialgs,lindstrom2025idsplat}, or on post-processing
heuristics (\textit{e.g.}, DBSCAN clustering on LiDAR
points~\cite{mao2025unire}) that require careful parameter tuning during
inference time, limiting their scalability to diverse real-world scenes. %

To address these challenges, we propose \methodname, a
{self-supervised}, {generalizable} and {decomposable} {multi-modal} 4D
\underline{s}patio-\underline{t}emporal \underline{r}econstruction model capable
of  performing  precise reconstruction and dynamic \underline{i}nstance
\underline{de}composition in a single forward pass.
\methodname leverages sparse LiDAR
to accurately anchor dense multi-image observations in a shared 3D space,
creating a unified spatio-temporal representation which is then
processed by a Point Transformer~\cite{wu2024ptv3}
to efficiently aggregate local contextual cues and predict
accurate scene geometry and flow.
Importantly, by associating each dynamic Gaussian primitive with a latent
instance token, \methodname generates a decomposable 4D scene.
Extensive experiments on the Waymo Open Dataset~\cite{sun2020waymo} and
PandaSet~\cite{xiao2021pandaset} demonstrate that \methodname achieves
state-of-the-art performance on 4D scene reconstruction with
multi-modal inputs, outperforming
existing approaches in scene flow estimation, image fidelity, and geometric
accuracy, while also learning %
dynamic instance decompositions for scene editing.
Overall, this work proposes a novel multi-modal reconstruction architecture and
introduces learnable instance decomposition.

\begin{figure*}
	\includegraphics[width=\linewidth]{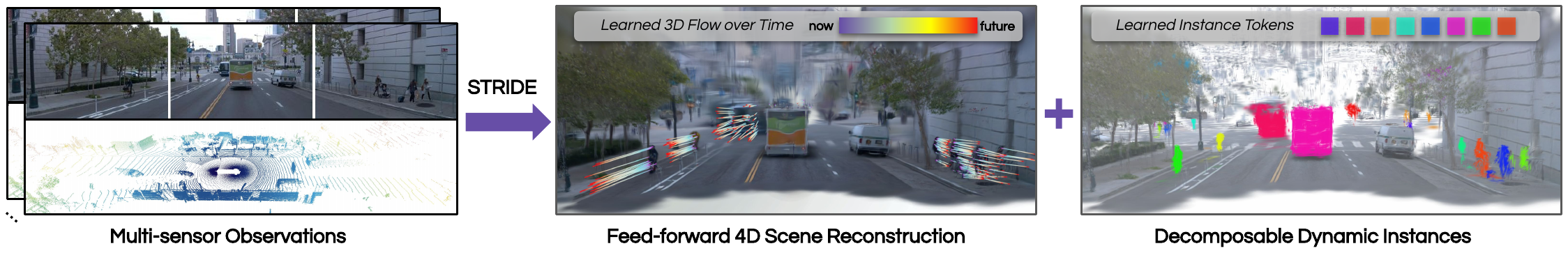}
	\vspace{-0.2in}
	\caption{\methodname performs \textit{self-supervised},
	\textit{generalizable} and \textit{decomposable} 4D driving scene
	reconstruction.}
	\label{fig:teaser}
	\vspace{-0.11in}
\end{figure*}
\section{Related Work}

\paragraph{Per-scene Reconstruction}
Differentiable rendering approaches such as NeRF~\cite{mildenhall2020nerf} and
3DGS~\cite{3dgs} were first introduced for high-quality static scene
reconstruction and later extended to dynamic driving scenes. A common paradigm
decomposes the scene into a static background and a set of dynamic actors using
human annotations (\textit{e.g.}, 3D bounding boxes or semantic
masks)~\cite{ost2021neural,unisim,yan2024street,zhou2024drivinggaussian,khan2024autosplat,hess2024splatad,chen2024omnire,turki2025simuli}.
While these methods achieve impressive visual fidelity, they optimize a separate
representation for each scene, which limits generalization to novel viewpoints
and incurs high computational cost.
Moreover, their reliance on 3D annotations increases cost and limits scalability
to large unlabeled datasets.
To eliminate annotation dependence, self-supervised per-scene methods leverage
motion cues, cycle consistency, and physics-informed
priors~\cite{yang2023emernerf,chen2023periodic,huang2024s3,peng2024desire,wei2024emd,sun2025splatflow}
to decompose static and dynamic elements directly from data. However, they
typically require complex multi-stage training such as separately estimating
geometry and motion~\cite{peng2024desire,sun2025splatflow}
or pre-trained vision models~\cite{oquab2023dinov2,yue2024fit3d} to provide
pseudo labels, making them sensitive to hyperparameters and difficult to scale.

\vspace{-0.05in}
\paragraph{Generalizable Reconstruction}
To overcome the lack of efficiency and generalization bottlenecks of per-scene
optimization, generalizable reconstruction methods train networks across many
scenes to predict scene representations directly from
observations~\cite{chen2021mvsnerf,wang2021ibrnet,charatan2023pixelsplat}. In
the driving domain, several feed-forward approaches have been proposed to handle
dynamic urban
scenes~\cite{tian2025drivingforward,miao2026evolsplat4d,chen2025dggt}, but they
still rely on 3D tracklets for dynamic actor handling, limiting their
scalability to large unlabeled datasets. To eliminate this annotation
dependence, self-supervised approaches predict 3D Gaussians and their velocities
without explicit
labels~\cite{yang2025storm,lu2026drivingrecon,wang2025flux4d,yu2026streetforward}.
However, these methods suffer from
limitations in both sensor modality and architectural design.
STORM~\cite{yang2025storm} and DrivingRecon~\cite{lu2026drivingrecon} are
camera-centric and cannot leverage LiDAR, a ubiquitous sensor in self-driving
that provides accurate depth measurements. %
They also reason densely in 2D image space rather than in the native 3D space of
Gaussian primitives, limiting their ability to recover accurate 3D geometry and
scene flow.
Conversely, Flux4D~\cite{wang2025flux4d} decodes Gaussians directly from LiDAR
points, achieving strong geometry but struggling in regions (\textit{e.g.},
distant buildings) with sparse LiDAR coverage.
Our approach addresses these limitations by reasoning in 3D via Point
Transformers~\cite{wu2024ptv3} over image pixels lifted with learned dense depth
without requiring any annotations.

\vspace{-0.05in}
\paragraph{Instance Decomposition for Driving Scenes}
Beyond reconstruction quality, applications such as scene editing and simulation
require a \textit{decomposable} representation where Gaussian primitives are
parsed into distinct object instances typically via 3D
annotations~\cite{unisim,miao2026evolsplat4d}.
Most recently, self-supervised methods~\cite{su2025dialgs,lindstrom2025idsplat}
demonstrate that instance-level decomposition can emerge without explicit 3D
cuboid labels. Specifically, DIAL-GS~\cite{su2025dialgs} leverages a pre-trained
2D instance segmentation model~\cite{maskrcnn2017} and 2D
tracking~\cite{aharon2022bot} to initialize instances, and then exploits
appearance-position inconsistency to identify dynamic instances and assign
instance-aware 4D Gaussians. IDSplat~\cite{lindstrom2025idsplat} uses zero-shot
video tracking anchored by LiDAR with a coordinated-turn smoothing scheme to
obtain instance trajectories. UniRe~\cite{mao2025unire} adopts DBSCAN clustering
on LiDAR points. However, all these approaches rely on pre-trained instance
models as initialization and per-scene optimization with scene-specific
regularization, or on post-processing heuristics which require careful parameter
tuning during inference time, limiting their scalability to diverse real-world
scenes. In contrast, although our method uses DBSCAN as initialization, it
learns to refine the imperfect initialization during training through a set of
learnable instance tokens that are jointly optimized with reconstruction, and it
does not require any test-time optimization or hyperparameter tuning at
inference time.

\vspace{-0.05in}
\paragraph{Image and Point Cloud Processing Architectures}
Convolutional Neural Networks (CNNs)~\cite{lecun2010convolutional} were the
first widely adopted architectures for 2D image
processing~\cite{iandola2016squeezenet, he2016identity, simonyan2014very,
krizhevsky2012imagenet}, due to their parameter efficiency, local inductive
bias, and translation invariance. These networks were subsequently extended to
3D to operate on voxelized point clouds~\cite{yang2018pixor,yin2021center},
often enhanced by sparse convolution operations~\cite{liu2015sparse}. However,
CNNs struggle to capture long-range dependencies due to their limited receptive
fields. More recently, Vision Transformers (ViTs)~\cite{dosovitskiy2021vit},
which process a tokenized image input via self-attention, have emerged as a more
scalable alternative for 2D images. Standard ViTs suffer from a critical
computational bottleneck due to the quadratic cost of modeling pairwise
interactions between all tokens. Efficient
variants~\cite{liu2021swin,dong2022cswin} were later introduced, restricting
attention operations to token subsets. However, these architectures rely on the
image's underlying grid structures, making them unsuitable for unstructured 3D
points. To bridge this gap, recent methods~\cite{wu2024ptv3,yue2025litept}
introduce structure to point clouds via serialization, allowing more efficient
self-attention operations within serialized chunks. Our method adopts
PTv3~\cite{wu2024ptv3} to efficiently process spatio-temporal observations.
\section{High-Fidelity Decomposable 4D Scene Representations with \methodname}

\begin{figure*}
    \includegraphics[width=\linewidth]{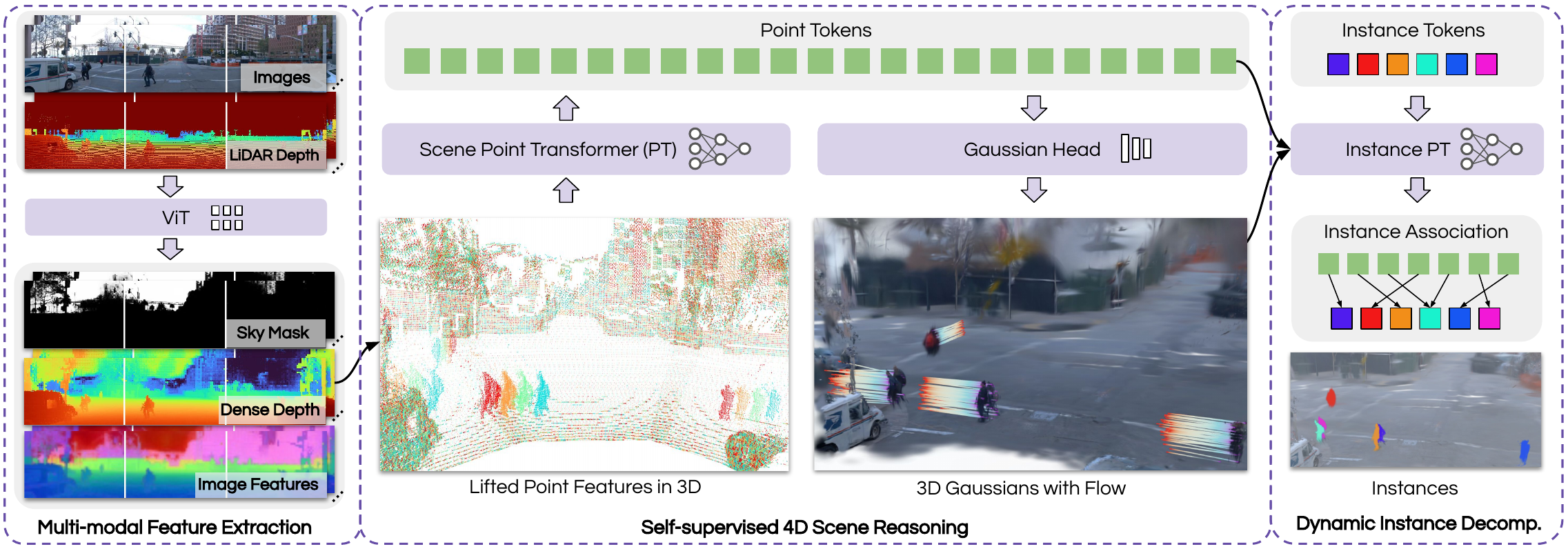}
    \caption{ Overview of \methodname. Given multi-view images and LiDAR depths
    over $T$ source timestamps, \methodname predicts dense depths, sky masks and
    image features with a vision transformer. We then lift and aggregate
    foreground non-sky image features across frames (colors represent times),
    and use a 3D point transformer to output foreground 3DGS. A parallel sky
    point transformer (not shown here in the figure) processes the sky region.
    The dynamic instance decomposition stage then learns to associate each
    dynamic 3DGS primitive to an instance token.}
    \label{fig:method}
    \vspace{-0.1in}
\end{figure*}

Given a sequence of posed camera images and LiDAR point clouds, we aim to
reconstruct the underlying 4D scene in a feed-forward manner. This
representation should capture scene geometry, appearance, motion, and dynamic
instance decompositions. To this end, we propose \methodname, a multi-modal
transformer-based architecture that predicts Gaussian primitives with associated
flow and dynamic instance assignments. \methodname consists of three key stages,
illustrated by Fig.~\ref{fig:method}. First, a multi-modal feature extraction
stage encodes LiDAR and camera inputs into a unified spatio-temporal feature
representation. Next, a 4D scene reasoning stage processes this representation
to decode a set of Gaussian primitives. Finally, a learnable decomposition stage
associates dynamic Gaussian primitives to a set of latent tokens, creating
instances based on token assignments. We now detail the problem formulation,
architecture of each stage, and self-supervised training objectives.

\subsection{Problem Formulation}
Our model takes as input multi-modal sensory observations from a modern
self-driving platform, consisting of 3D LiDAR point clouds $\mathbf{P}^{(t)} \in
\mathbb{R}^{N_t \times 3}$ and multi-view camera images $\mathbf{I}^{(t, v)} \in
\mathbb{R}^{H\times W \times 3}$ captured across timesteps $t$ and views $v$,
along with calibration parameters to transform between the 3D space and each 2D
image space. Following~\cite{yang2025storm,wang2025flux4d}, our model outputs a
set of 3D Gaussians $\{\mathbf{g}_i\}$ to model the underlying scene. Each
Gaussian $\mathbf{g}_i$ is parameterized by its centroid position ($\mu_i \in
\mathbb{R}^3$), scale ($\sigma_i \in \mathbb{R}^3$), orientation quaternion
($q_i \in \mathbb{R}^4$), color ($z_i \in \mathbb{R}^3$), opacity ($\alpha_i \in
\mathbb{R}$) and a velocity vector ($\mathbf{v}_i \in \mathbb{R}^3$). Our model
additionally learns to decompose the scene into a static component and a set of
dynamic instances. Specifically, Gaussians in the scene are partitioned into
either the static set $\mathcal{G}_{\text{static}}$ or one of $M$ dynamic
instance sets $\{\mathcal{G}_{\text{dyn}}^m\}_{m=1}^M$.

\subsection{Multi-Modal Feature Extraction with Vision Transformers}
\label{sec:stage1}
To reconstruct high-fidelity 4D scene representations, it is crucial to fully
leverage image observations for their dense appearance and semantic cues.
However, lifting them to 3D requires accurate per-pixel depth. On the other
hand, LiDAR provides accurate but sparse geometric measurements. To exploit
both, our approach performs LiDAR-guided depth estimation to physically anchor
the visual features in 3D. For each camera image $\mathbf{I}^{(t, v)}$, we
project the LiDAR points $\mathbf{P}^{(t)}$ onto the image to derive a sparse
LiDAR depth map $\mathbf{D}_{\text{lidar}}^{(t, v)} \in \mathbb{R}^{H\times W}$.
We additionally define a LiDAR depth availability mask
$\mathbf{M}_{\text{lidar}}^{(t, v)} \in \{0, 1\}^{H\times W}$ to explicitly
distinguish pixels without a LiDAR depth measurement. We concatenate
$(\mathbf{I}^{(t, v)}, \mathbf{D}_{\text{lidar}}^{(t, v)},
\mathbf{M}_{\text{lidar}}^{(t, v)})$ to form a 5-channel input, which we then
process using a vision transformer (ViT) encoder~\cite{dosovitskiy2021vit}. The
ViT first encodes the image into a sequence of positionally encoded tokens. The
image tokens are subsequently processed with multiple self-attention
layers~\cite{vaswani2017attention}, and decoded by parallel multi-layer
perceptron (MLP) layers to obtain per-pixel depth estimation $\mathbf{D}^{(t,v)}
\in \mathbb{R}^{H\times W}$, sky mask $\mathbf{S}^{(t,v)}\in [0,1]^{H\times W}$
and feature maps $\mathbf{F}^{(t,v)}\in\mathbb{R}^{H\times W \times C}$. We use
the predicted sky mask to decouple the sky and foreground entities.

\subsection{4D Scene Reasoning with Point Transformers}
\label{sec:stage2}
\paragraph{Foreground Point Feature Construction}
We now lift foreground image features into a unified 3D feature representation.
Reasoning explicitly in 3D is essential for accurately predicting 3D scene flow,
as it naturally resolves 2D perspective distortions and operates on metric
distances. Specifically, we back-project each foreground pixel feature in
$\mathbf{F}^{(t,v)}$ using the predicted depth and known calibration parameters
to obtain a 3D point feature, which is subsequently augmented with embeddings of
3D $xyz$ coordinates, camera time $t$, view $v$, and pixel ray
directions~\cite{plucker1865new}. We aggregate these 3D point features across
all views $v$ and times $t$ to obtain a unified 3D feature point cloud
$\mathcal{F}_{\text{fg}}$.

\vspace{-0.05in}
\paragraph{Point-Transformer Backbone}
We adopt a point transformer backbone~\cite{wu2024ptv3} to predict scene
appearance, geometry, and flow from $\mathcal{F}_{\text{fg}}$. Prior
feed-forward reconstruction works predominantly rely on sparse 3D convolution
backbones~\cite{wang2025flux4d,shi2025unisplat}, which suffer from limited
receptive fields due to their local convolution kernels, and thus struggle to
capture long-range correspondences necessary for accurate flow estimation
(\emph{e.g.} \ on high-speed actors). In contrast, point transformers
efficiently capture non-local dependencies via multi-scale patch-based
attention. \methodname treats foreground 3D features $\mathcal{F}_{\text{fg}}$
as point tokens and processes them with a point transformer. The refined point
features $\mathcal{F}'_{\text{fg}}$ are fed into MLP decoders to predict
Gaussian parameters for each 3D foreground point.

\vspace{-0.05in}
\paragraph{Sky Modeling}
While foreground pixels can be assigned a specific 3D position, the depths of
sky pixels are typically not well-defined or significantly farther away.
Therefore, we model the sky with a sky dome, following~\cite{wang2025flux4d}.
Specifically, we initialize a template Fibonacci point cloud sphere with a
pre-defined radius of 400 meters, and use the learned sky mask to filter out
points that do not project onto the sky regions of any input image. Each point's
feature is initialized as its 3D $xyz$ coordinates, $rgb$ values via image
projection, and a 3D scale based on the point's average distance to its three
nearest neighbors. This constructs a $N_{\text{sky}} \times 9$ input. We adopt a
separate lightweight point transformer to process the initial sky points and
decode the parameters for $N_{\text{sky}}$ sky Gaussians.

\subsection{Dynamic Object Decomposition}
\label{sec:stage3}
In this stage, we organize the foreground Gaussian primitives into a more
structured object-centric representation. Crucially, Gaussians moving together
belong to the same underlying instance. Therefore, dynamic instance
decomposition can emerge from the same motion cues that self-supervise scene
flow. To this end, this stage introduces a set of latent dynamic instance
tokens, where each token represents a single moving entity in the scene. Each
Gaussian primitive is then associated to a single instance token, creating
dynamic instance decompositions based on token associations.

\paragraph{Initialization}
To efficiently decompose dynamic instances, we first isolate the dynamic
Gaussians. For each foreground Gaussian $\mathbf{g}_{\text{fg}, i}$ with an
associated velocity $\mathbf{v}_i$, we apply a velocity threshold $\tau$ and
obtain a set of $N_{\text{dyn}}$ dynamic point features
$\mathcal{F}_{\text{dyn}} = \{ \mathbf{f}'_{\text{fg}, i} \mid \| \mathbf{v}_i
\|_2 > \tau \}$. Next, we initialize a set of spatial instance tokens by first
aligning the dynamic Gaussians to a common reference time and then clustering
them based on their spatial proximity via
DBSCAN~\cite{campello2015hierarchical}, yielding a set of cluster centroids $\{
\mathbf{c}_j \}_{j=1}^M$. From each cluster centroid, we initialize an instance
token with the centroid's 3D position and a learnable token embedding, yielding
an initial set of $M$ instance tokens $\{\mathbf{t}_j\}_{j=1}^M$.

\paragraph{Token-Point Association}
We associate dynamic Gaussians to tokens via a differentiable similarity matrix.
To compute this, we concatenate the spatial point features and instance tokens,
and process them jointly through another Point Transformer responsible for
decomposition. The output is an updated set of point features $\{
\mathbf{f}'_{\text{dyn},i} \}_{i=1}^{N_{\text{dyn}}}$ and token features
$\{\mathbf{t}_j\}_{j=1}^M$. Next, we compute the feature similarity between
Gaussian $i$ and token $j$:

\begin{equation}
d_{\text{feat}}(i, j) = 0.5
\cdot\left (\frac {\mbox{H}_p(\mathbf{f}'_{\text{dyn},
    i})^\top \mbox{H}_t(\mathbf{t}_j)} {\| \mbox{H}_p(\mathbf{f}'_{\text{dyn},
    i}) \| \| \mbox{H}_t(\mathbf{t}_j) \|} + 1\right ), 
\end{equation}
    where $\mbox{H}_p$ and $\mbox{H}_t$ are MLPs projecting the point and token
    features into a shared latent space, and the normalization ensures the
    similarity score is in the range [0, 1]. In addition to feature-based
    similarity, we inject a spatial bias term, as intuitively, an instance token
    should not govern faraway Gaussians. To achieve this, we compute a spatial
    alignment term between per-Gaussian centroid $\mathbf{\mu}_i$ and token
    centroid $\mathbf{c}_j$: $d_{\text{spatial}}(i, j) = \| \mathbf{\mu}_i-
    \mathbf{c}_j \|_2$. Finally, we also predict an existence term $\zeta_j =
    \mbox{Sigmoid}(\text{MLP} (\mathbf{t}_j))$ for each token, allowing our
    model to directly suppress redundant tokens. The final similarity score is
    computed as $s_{i,j} = \zeta_j \bigg( d_{\text{feat}}(i, j) - \text{min}(1,
    \lambda_{\text{spatial}} d_{\text{spatial}}(i, j)) \bigg)$, where clamping
    is applied to handle instances with large spatial extent. Based on these
    similarity scores, we construct an explicit decomposition of the dynamic
    Gaussian primitives: $\mathcal{G}_{\text{dyn}}^m = \{ \mathbf{g}_i \mid \
    \arg\max_j s_{i,j} = m \}$.

\subsection{Self-Supervised Training Objectives}
Our model is trained with self-supervised training objectives in two stages. In
the first stage, we train the multi-modal feature extraction and 4D scene
reasoning modules to decode accurate geometry, appearance and motion of the
scene. In the second stage, we train the dynamic instance decomposition module
while keeping the previous modules frozen.

\paragraph{Reconstruction Supervision}
Following previous work~\cite{yang2025storm}, we use the predicted velocities to
move all Gaussians with a linear motion model to render at a target time step.
We employ standard photometric reconstruction losses
$\mathcal{L}_{\text{photo}}$ and a velocity regularization term
$\mathcal{L}_{\text{v-reg}} = \sum_i^N \| \mathbf{v}_i \|_1$. The photometric
loss is a combination of L2 rendered RGB loss, perceptual
loss~\cite{zhang2018perceptual}, and L1 rendered depth loss.
Following~\cite{yang2025storm}, we also employ an opacity loss
$\mathcal{L}_{\text{opacity}}$ to encourage zero rendered opacity in the sky
region.  In addition, we incorporate an L1 loss $\mathcal{L}_{\text{mde}}$ to
supervise $\mathbf{D}^{(t,v)}$ against sparse
$\mathbf{D}_{\text{lidar}}^{(t,v)}$, as well as a binary cross-entropy sky mask
loss $\mathcal{L}_{\text{sky}} = \sum_{t, v} \text{BCE} (\mathbf{S}^{(t,v)},
{\mathbf{S}^*}^{(t,v)})$, supervised by off-the-shelf sky segmentation masks
${\mathbf{S}^*}^{(t,v)}$ following \cite{yang2025storm}. The final loss term in
this stage is a weighted sum $\mathcal{L}_{\text{recon}} =
\mathcal{L}_{\text{photo}} + \lambda_{\text{v-reg}} \mathcal{L}_{\text{v-reg}} +
\lambda_{\text{opacity}} \mathcal{L}_{\text{opacity}} + \lambda_{\text{mde}}
\mathcal{L}_{\text{mde}} + \lambda_{\text{sky}} \mathcal{L}_{\text{sky}}$.

\vspace{-0.05in}
\paragraph{Decomposition Supervision}
To supervise the assignment similarity $s_{i,j}$ without human-annotated
instance labels, we leverage the intuition that Gaussians belonging to the same
dynamic instance should move together. Therefore, motion cues from
$\mathcal{L}_{\text{recon}}$ should naturally provide a supervision signal for
learning dynamic instance decomposition as well. To achieve this, we simply need
each Gaussian's velocity to be a differentiable function of its instance
assignment. Thus, for each instance token $j$ with feature $\mathbf{t}_j$, we
use an MLP to decode a velocity $\mathbf{v}_{\text{tok}, j}\in \mathbb{R}^3$.
Then, for each dynamic Gaussian $i$, we assign an instance-dependent velocity
\begin{equation}
\mathbf{u}_i = \sum_j{w_{i,j}\mathbf{v}_{\text{tok}, j}} +
\tanh(\mbox{MLP}(\mathbf{f}'_{\text{dyn}, i})),
\end{equation}
where the first term decodes velocity from token associations with $\mathbf{w}_i
= \text{one\_hot}(\arg\max(\mathbf{s}_i))$, and the second term introduces a
per-Gaussian residual velocity to capture non-rigid deformations. We constrain
the residual velocity with a $\tanh$ activation such that $\mathbf{u}_i$ should
be primarily dominated by the token velocity. By replacing the original
per-Gaussian velocity $\mathbf{v}_i$ with the token-based per-point velocity
$\mathbf{u}_i$, the reconstruction loss $\mathcal{L}_{\text{recon}}$ supervises
both the token velocities and assignments, naturally clustering Gaussians that
move together into the same instance. Since $w_{i,j}$ is a discrete argmax
assignment, we adopt the Straight-Through Estimator (STE)~\cite{bengio2013ste}
in the backward pass to enable our instance learning formulation.

The reconstruction objective alone, however, may not be sufficient to discourage
over-decomposition, where excess token initialization may lead to multiple
tokens governing different parts of the same instance. To mitigate this, we
introduce a spatial smoothness prior that encourages spatially close Gaussians
with similar velocities to share the same token assignment. For each dynamic
Gaussian $i$, we first find the most popular instance assignment among its
spatial and kinematic neighbors:
\begin{align}
\hat{y}_i = \mbox{\texttt{Mode}} \left( \left\{ \arg\max(\mathbf{s}_k) \mathrel{\Big|} \| \mathbf{\mu}_i - \mathbf{\mu}_k \|_2 < \tau_{\text{dist}}, \|
\mathbf{v}_i - \mathbf{v}_k \|_2 < \tau_{\text{vel}} \right\} \right),
\end{align}
where $\tau_{\text{dist}}$ and $\tau_{\text{vel}}$ are pre-defined thresholds.
We then align the point's soft assignment distribution with this local consensus
via a cross-entropy loss: $\mathcal{L}_{\text{smooth}} =
\sum_i{\mbox{CE}(\mbox{softmax}(\mathbf{s}_i), \mbox{one\_hot}(\hat{y}_i))}$. By
penalizing deviations from the local majority, this loss suppresses
over-decomposition and encourages kinematically cohesive regions to collapse
onto a single instance token. The overall loss term in this stage is
$\mathcal{L}_{\text{decomp}} = \mathcal{L}_{\text{photo}} +
\lambda_{\text{v-reg}} \mathcal{L}_{\text{v-reg}} + \lambda_{\text{smooth}}
\mathcal{L}_{\text{smooth}}$.

\section{Experiments}

\begin{table}[t]\centering\scriptsize
\setlength{\tabcolsep}{2.5pt}
\begin{tabular}{lccrrrrrrrrrr}\toprule
\multirow{2}{*}{Method} &\multicolumn{2}{c}{Model Input} &\multicolumn{3}{c}{Dynamic} &\multicolumn{3}{c}{Full Image$^\dagger$} &\multicolumn{4}{c}{Scene Flow} \\\cmidrule(lr){2-3}\cmidrule(lr){4-6}\cmidrule(lr){7-9}\cmidrule(lr){10-13}
& Camera & LiDAR &PSNR$\uparrow$ &SSIM$\uparrow$ &D-RMSE$\downarrow$ &PSNR$\uparrow$ &SSIM$\uparrow$ &D-RMSE$\downarrow$ &EPE3D$\downarrow$ &Acc 5$\uparrow$ &Acc 10$\uparrow$ &Angle$\downarrow$ \\\midrule
STORM~\cite{yang2025storm} & \checkmark & &22.10 &0.624 &7.50 &26.38 &0.794 &5.48 &0.276 &81.12 &85.61 &0.658 \\
STORM+$^\ast$~\cite{yang2025storm} & \checkmark & \checkmark & \underline{22.57} & \underline{0.661} & \underline{4.20} & \textbf{27.34} & \textbf{0.830} & \underline{2.22} & \underline{0.200} & 86.27 & 89.39 & 0.485 \\
Flux4D-ff$^\ast$~\cite{wang2025flux4d} & \checkmark & \checkmark &20.62 &0.548 &8.71 &23.16 &0.707 &4.98 &0.246 &\underline{89.85} &\underline{91.62} &\underline{0.436} \\
\rowcolor{lightgreen} Ours & \checkmark &\checkmark &\textbf{23.16} &\textbf{0.698} &\textbf{3.89} &\underline{27.21} &\underline{0.829} &\textbf{2.14} &\textbf{0.161} &\textbf{91.32} &\textbf{93.05} &\textbf{0.307} \\
\bottomrule
\end{tabular}
\caption{\textbf{[WOD]} 4D Reconstruction results. $^\ast$ denotes our re-implementation. $^\dagger$ denotes non-sky region. \label{tab:wod-recon}}
\end{table}
\begin{table}[t]\centering\small
\resizebox{0.9\textwidth}{!}{ %
\setlength{\tabcolsep}{3.5pt}
\begin{tabular}{llrrrrrrrrr}\toprule
\multirow{2}{*}{Split} & \multirow{2}{*}{Method} & \multicolumn{4}{c}{Dynamic} & \multicolumn{4}{c}{Full Image$^\dagger$} \\
\cmidrule(lr){3-6} \cmidrule(lr){7-10}
& &PSNR$\uparrow$ &SSIM$\uparrow$ &D-MAE$\downarrow$ &V-RMSE$\downarrow$ &PSNR$\uparrow$ &SSIM$\uparrow$ &D-MAE$\downarrow$ &V-RMSE$\downarrow$ \\\midrule
\multirow{4}{*}{\rotatebox[origin=c]{90}{Interp.}}
& STORM$^\ast$~\cite{yang2025storm} &17.65 &0.367 &5.24 &0.203 &20.79 &0.508 &4.80 &0.238 \\
& STORM+$^\ast$~\cite{yang2025storm} & 18.39 &0.382 &2.59 &0.195 &\underline{21.82} &0.520 &1.38 &\underline{0.204} \\
& Flux4D-ff~\cite{wang2025flux4d} & \underline{18.62} &\textbf{0.454} &\underline{2.06} &\underline{0.181} &20.88 &\underline{0.575} &\underline{1.37} &0.211 \\
& \cellcolor{lightgreen} Ours &\cellcolor{lightgreen}\textbf{18.92} &\cellcolor{lightgreen}\underline{0.444} &\cellcolor{lightgreen}\textbf{1.54} &\cellcolor{lightgreen}\textbf{0.131} &\cellcolor{lightgreen}\textbf{22.39} &\cellcolor{lightgreen}\textbf{0.583} &\cellcolor{lightgreen}\textbf{0.91} &\cellcolor{lightgreen}\textbf{0.154}  \\
\midrule
\multirow{4}{*}{\rotatebox[origin=c]{90}{Extrap.}}
& STORM$^\ast$~\cite{yang2025storm} & 16.61 &0.338 &5.82 &0.218 &19.63 &0.489 &5.19 &0.251 \\
& STORM+$^\ast$~\cite{yang2025storm} & 17.72 &0.361 &3.23 &0.192 &\underline{21.02} &0.505 &1.69 &0.215 \\
& Flux4D-ff~\cite{wang2025flux4d} & \underline{17.88} &\underline{0.403} &\underline{2.62} &\underline{0.171} &20.04 &\textbf{0.540} &\underline{1.65} &\underline{0.199} \\
& \cellcolor{lightgreen} Ours &\cellcolor{lightgreen}\textbf{18.65} &\cellcolor{lightgreen}\textbf{0.414} &\cellcolor{lightgreen}\textbf{1.74} &\cellcolor{lightgreen}\textbf{0.134} &\cellcolor{lightgreen}\textbf{21.45} &\cellcolor{lightgreen}\underline{0.529} &\cellcolor{lightgreen}\textbf{1.09} &\cellcolor{lightgreen}\textbf{0.154} \\
\bottomrule
\end{tabular}
}
\vspace{0.03in}
\caption{\textbf{[PandaSet]} 4D Reconstruction results on interpolated frames and extrapolated frames. STORM$^\ast$ results are from~\cite{wang2025flux4d}. STORM+$^\ast$ is our multi-modal re-implementation. $^\dagger$ denotes non-sky region. \label{tab:pandaset-recon-all}}
\vspace{-0.15in}
\end{table}

We now evaluate \methodname~ in terms of 4D scene reconstruction and dynamic
instance decomposition. First, \methodname~ improves 3D flow estimation and
dynamic actor reconstruction, primarily through leveraging multi-modal inputs
with a point-transformer backbone. Second, our learnable decomposition module
can further improve over a strong clustering-based
baseline~\cite{campello2015hierarchical}. We detail experimental setup,
baselines, and results in this section. Please refer to the appendix for more
details.

\subsection{Self-Supervised and Generalizable 4D Scene Reconstruction}
\paragraph{Experimental Setup}
We evaluate 4D reconstruction on two real-world driving datasets, Waymo Open
Dataset~\cite{sun2020waymo} (WOD) and PandaSet~\cite{xiao2021pandaset}. On WOD,
we follow STORM's sparse-input setup and metrics~\cite{yang2025storm}, where we
train and evaluate on 2-second clips consisting of 20 frames, with frame 0, 5,
10, 15 as input and evaluation done on the remaining frames. On PandaSet, we
strictly follow Flux4D's dense-input setup and metrics~\cite{wang2025flux4d},
where we use 1.5-second clips, with frame 0, 2, 4, 6, 8, 10 as input and
evaluate on frames 1, 3, 5, 7, 9 for interpolation and frames 11-15 for
extrapolation. We report PSNR, SSIM, depth and velocity errors for full images
and dynamic regions. Please refer to the appendix for more details.

\paragraph{Baselines} We compare with self-supervised generalizable methods
STORM~\cite{yang2025storm} and Flux4D~\cite{wang2025flux4d}. Since STORM only
uses LiDAR for supervision, we implement a multi-modal variant \emph{STORM+}
that takes LiDAR depth maps and availability masks as input. For Flux4D, we use
only its feed-forward stage, denoted \emph{Flux4D-ff}, for a fair comparison to
feed-forward methods.

\begin{figure*}
	\includegraphics[width=\linewidth]{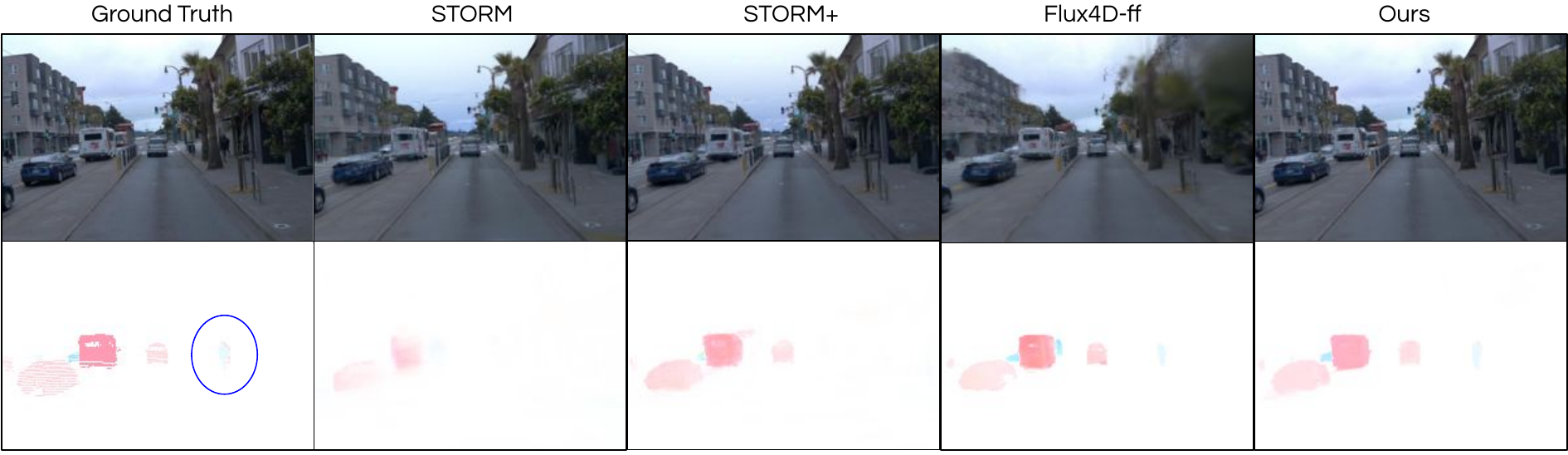}
	\caption{ Qualitative comparisons of rendered RGB and flow images against
		SoTA. Our method has better image quality in dynamic regions, and
		produces more accurate flows, especially for the pedestrians on the
		right.}
	\label{fig:qual-4d-recon}
\end{figure*}

\paragraph{4D Reconstruction Improvements} Results on WOD
(Table~\ref{tab:wod-recon}) show that our method produces significantly better
scene flow as indicated by the EPE3D and flow angle metrics, enabling better
reconstruction quality on dynamic regions. While STORM+ has marginally better
full image PSNR and SSIM, it is significantly worse in dynamic regions and flow
estimation, indicating a lower quality scene representation. As Flux4D-ff relies
solely on LiDAR for Gaussian initialization, it has weaker performance in the
sparse view setting. On the denser-input PandaSet setting, \methodname again
achieves the best overall performance on both interpolation and extrapolation
views (Table~\ref{tab:pandaset-recon-all}). Fig.~\ref{fig:qual-4d-recon} shows a
qualitative example, where we have better image quality and more accurate flow
estimation, especially for the pedestrians on the right.

\subsection{Dynamic Instance Decomposition}
\begin{table}[t]\centering\scriptsize
\begin{tabular}{lrrrrrrrr}\toprule
&\multicolumn{4}{c}{Precision @ IoU} &\multicolumn{4}{c}{Recall @ IoU} \\\cmidrule(lr){2-5}\cmidrule(lr){6-9}
\multirow{-2}{*}{Method} &Mean$\uparrow$ &0.1$\uparrow$ &0.3$\uparrow$ &0.5$\uparrow$ &Mean$\uparrow$ &0.1$\uparrow$ &0.3$\uparrow$ &0.5$\uparrow$ \\\midrule
DBSCAN~\cite{campello2015hierarchical} & 51.03 &58.27 &52.29 &42.54 &71.43 &82.62 &72.30 &59.39 \\
\color{darkgray} Mask R-CNN~\cite{maskrcnn2017} & \color{darkgray} 63.17 & \color{darkgray} 71.62 & \color{darkgray} 65.23 & \color{darkgray} 52.66 & \color{darkgray} 71.88 & \color{darkgray} 76.36 & \color{darkgray} 73.55 & \color{darkgray} 65.74 \\
Mask R-CNN~\cite{maskrcnn2017} + Tracker~\cite{aharon2022bot} & 47.25 & 55.32 & 48.72 & 37.71 & 73.11 & 83.73 & 76.19 & 59.42 \\
DIAL-GS Dynamic Instance Labels~\cite{su2025dialgs} & 33.93 & 38.38 & 34.59 & 28.81 & 23.88 & 26.69 & 24.47 & 20.48 \\
\rowcolor{lightgreen} Ours (Learned) & \textbf{53.40} &\textbf{62.03} &\textbf{55.33} &\textbf{42.84} &\textbf{74.23} &\textbf{85.33} &\textbf{77.23} &\textbf{60.13} \\
\bottomrule
\end{tabular}
\vspace{0.05in}
\caption{\textbf{[WOD]} 2D Dynamic instance segmentation metrics. \label{tab:wod-instance-dbscan}}
\vspace{-0.1in}
\end{table}
\begin{table}[t]\centering\scriptsize
\begin{tabular}{lrrrrrrrr}\toprule
&\multicolumn{4}{c}{Precision @ IoU} &\multicolumn{4}{c}{Recall @ IoU} \\\cmidrule(lr){2-5}\cmidrule(lr){6-9}
\multirow{-2}{*}{Method} &Mean$\uparrow$ &0.1$\uparrow$ &0.3$\uparrow$ &0.5$\uparrow$ &Mean$\uparrow$ &0.1$\uparrow$ &0.3$\uparrow$ &0.5$\uparrow$ \\\midrule
DBSCAN~\cite{campello2015hierarchical} & 44.23 &58.35 &45.14 &29.19 &52.25 &69.28 &52.78 &\textbf{34.70} \\
\color{darkgray} Mask R-CNN~\cite{maskrcnn2017} & \color{darkgray} N/A & \color{darkgray} N/A & \color{darkgray} N/A & \color{darkgray} N/A & \color{darkgray} N/A & \color{darkgray} N/A & \color{darkgray} N/A & \color{darkgray} N/A \\
Mask R-CNN~\cite{maskrcnn2017} + Tracker~\cite{aharon2022bot} & 43.33 & 58.97 & 43.86 & 27.18 & 52.86 & 70.50 & 54.34 & 33.73 \\
DIAL-GS Dynamic Instance Labels~\cite{su2025dialgs} & 33.54 & 43.34 & 35.13 & 22.15 & 16.39 & 20.57 & 17.32 & 11.30 \\
\rowcolor{lightgreen} Ours (Learned) & \textbf{46.98} &\textbf{63.64} &\textbf{47.87} &\textbf{29.41} &\textbf{53.43} &\textbf{71.15} &\textbf{54.74} &\underline{34.41} \\
\bottomrule
\end{tabular}
\vspace{0.05in}
\caption{\textbf{[WOD]} 3D Dynamic instance segmentation metrics. \label{tab:wod-instance-dbscan-3d}}
\vspace{-0.1in}
\end{table}

\begin{figure*}
	\includegraphics[width=\linewidth]{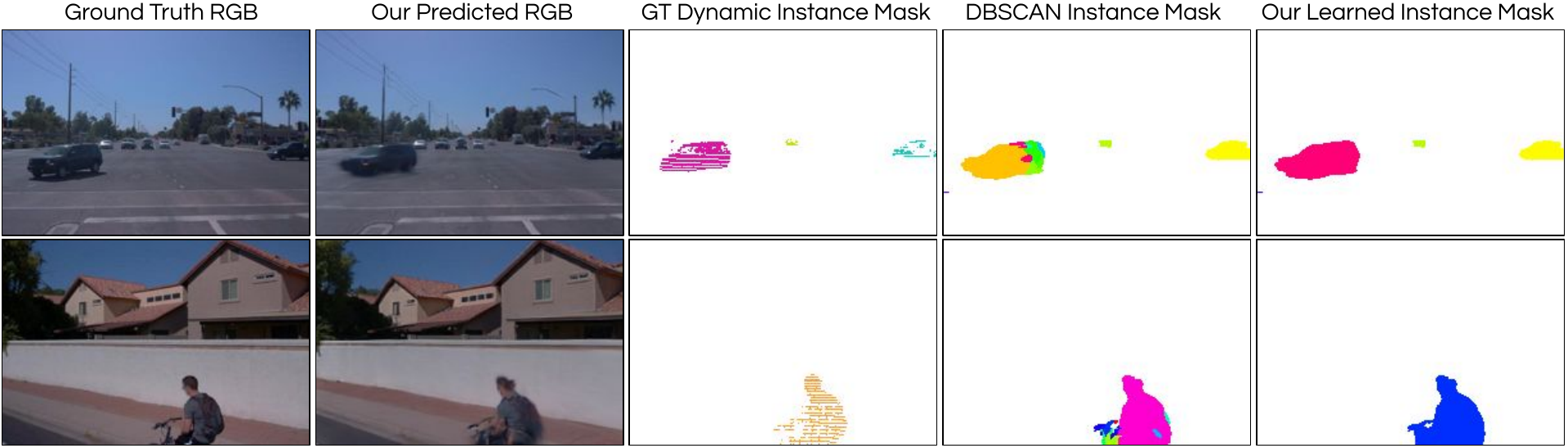}
	\caption{ Qualitative comparisons of rendered dynamic instance masks. While
		DBSCAN over-decomposes on fast-moving and irregularly shaped actors, our
		method outputs a coherent mask for each instance. }
	\label{fig:qual-instance}
\end{figure*}

\paragraph{Setup} A new capability enabled by our method is learnable dynamic
instance decomposition. We evaluate the per-frame dynamic instance decomposition
quality in the same WOD setting, where our model takes frame 0, 5, 10, 15 as
input, and predicts 3DGS with velocities and instance IDs. We adopt both 2D and
3D instance segmentation metrics on rendered 2D instance masks and 3D instance
segmentations respectively. Similar to the flow evaluation~\cite{yang2025storm},
we evaluate on input context frames.

\paragraph{Baselines} As we are the first to propose the dynamic instance
decomposition task in the self-supervised, generalizable 4D reconstruction
setting, we use the clustering-based initialization introduced in
Section~\ref{sec:stage3} as a strong baseline. This also directly ablates the
learning component of our instance decomposition module. Unlike token
initialization, which only uses cluster centroids, the baseline directly uses
the clustering outputs as the final instance decomposition. We additionally
design a few more baselines based on the per-scene instance-aware method
DIAL-GS~\cite{su2025dialgs}. We run the pre-trained 2D instance segmentation
model Mask R-CNN~\cite{maskrcnn2017} and a 2D tracker~\cite{aharon2022bot} to
derive per-pixel instance IDs, and then associate each 3DGS reconstructed by
STRIDE with its source pixel's instance ID. On top of this, we evaluate
DIAL-GS's dynamic instance labels, which employ a dynamic instance filtering
heuristic after applying Mask R-CNN and tracking. As a reference, we also
directly evaluate the Mask R-CNN instances in 2D, which, unlike our method and
other baselines which perform instance segmentation in 4D, only provides
per-frame 2D instances in the image space and cannot be evaluated with 3D
metrics. 

\paragraph{Metrics} We use the standard IoU-based precision and recall metrics
for 2D and 3D dynamic instance segmentation evaluation. For 2D metrics, we
construct the ground-truth 2D dynamic instance masks using ground-filtered LiDAR
points inside human-annotated 3D bounding boxes of dynamic objects. We match the
predicted instance masks with the ground-truth instance masks via Hungarian
matching, and then compute precision and recall at different IoU thresholds. We
report the mean precision and recall over IoU thresholds 0.1, 0.3, 0.5. For 3D
instance segmentation metrics, we similarly assign each LiDAR point a
ground-truth instance ID if it is inside a labelled cuboid, and not part of the
ground annotations. We then assign each LiDAR point a predicted instance ID
based on the ID of the 3DGS with the highest opacity at the queried LiDAR point.
Each ID then corresponds to a point set for us to measure 3D point-based IoU and
derive per-frame instance metrics. The metrics treat all static ground-truth
actors as ignores, so the Mask R-CNN-related baselines are not penalized for
including static instances. Please refer to the appendix for more details.

\begin{figure*}
    \includegraphics[width=\linewidth]{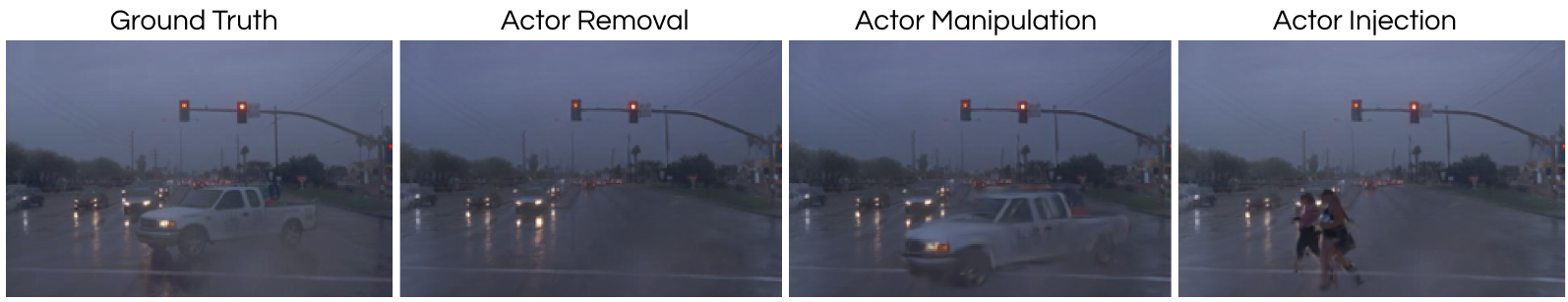}
    \caption{ Applications of \methodname: Our instance decomposition enables
        scene editing such as actor removal, manipulation, and injection,
        enabling creation of new scenarios for autonomy development. }
    \label{fig:qual-editing}
\end{figure*}

\paragraph{Results} As shown in Table~\ref{tab:wod-instance-dbscan} and
Table~\ref{tab:wod-instance-dbscan-3d}, our learnable instance module
consistently outperforms all 4D instance segmentation baselines in almost all
precision and recall metrics for both 2D and 3D. Since the DBSCAN baseline is
identical to the instance token initialization, this comparison shows that
improvements come purely from training with self-supervised 4D reconstruction
signals and the smoothness prior. Fig.~\ref{fig:qual-instance} shows a
qualitative example, where our method produces more coherent instance masks for
the cyclist and cars. This confirms our intuition that using the same motion
cues that supervise scene flow helps improve dynamic instance decomposition. In
addition, Mask R-CNN + tracker has limited occlusion reasoning and tracking in
2D. DIAL-GS’s view warping-based dynamic filtering heuristic aggressively
filtered out many dynamic actors, severely hurting both precision and recall as
the number of true positive matches decreased. With our learned instances,
\methodname enables controllable scene manipulation, such as actor removal,
injection, and placement as seen in Fig.~\ref{fig:qual-editing}.

\subsection{Ablation}

\begin{table}[t]\centering\scriptsize
\setlength{\tabcolsep}{2.5pt}
\begin{tabular}{llrrrrrrrrrr}\toprule
\multirow{2}{*}{2D Backbone} & \multirow{2}{*}{3D Backbone} &\multicolumn{3}{c}{Dynamic} &\multicolumn{3}{c}{Full Image$^\dagger$} &\multicolumn{4}{c}{Flow} \\\cmidrule(lr){3-5}\cmidrule(lr){6-8}\cmidrule(lr){9-12}
& &PSNR$\uparrow$ &SSIM$\uparrow$ &D-RMSE$\downarrow$ &PSNR$\uparrow$ &SSIM$\uparrow$ &D-RMSE$\downarrow$ &EPE3D$\downarrow$ &Acc 5$\uparrow$ &Acc 10$\uparrow$ &Angle$\downarrow$ \\\midrule
Cross-time ViT & N/A &22.08 &0.629 &4.46 &\textbf{26.84} &0.816 &2.40 &0.207 &87.59 &89.98 &0.593 \\
Per-image ViT & SparseConvUNet &21.01 &0.572 &5.46 &25.85 &0.794 &2.60 &0.385 &87.38 &88.70 &0.750 \\\midrule
\rowcolor{lightgreen} Per-image ViT & PTv3 &\textbf{22.67} &\textbf{0.667} &\textbf{4.17} &\underline{26.78} &\textbf{0.818} &\textbf{2.20} &\textbf{0.180} &\textbf{91.39} &\textbf{91.84} &\textbf{0.382} \\
\bottomrule
\end{tabular}
\caption{\textbf{[WOD]} Backbone ablations. $^\dagger$ denotes non-sky region.
	 \label{tab:ablations-backbone}}
\end{table}
\begin{table}[t]\centering\small
\setlength{\tabcolsep}{0.5pt}
\begin{tabular}{cccrrrrrrrrrr}\toprule
&& &\multicolumn{3}{c}{Dynamic} &\multicolumn{3}{c}{Full Image$^\dagger$} &\multicolumn{4}{c}{Flow} \\\cmidrule(lr){4-6}\cmidrule(lr){7-9}\cmidrule(lr){10-13}
\multirow{-2}{*}{Image} &\multirow{-2}{*}{\shortstack{LiDAR\\Depths}} &\multirow{-2}{*}{\shortstack{LiDAR\\Points}} &PSNR$\uparrow$ &SSIM$\uparrow$ &D-RMSE$\downarrow$ &PSNR$\uparrow$ &SSIM$\uparrow$ &D-RMSE$\downarrow$ &EPE3D$\downarrow$ &Acc 5$\uparrow$ &Acc 10$\uparrow$ &Angle$\downarrow$ \\\midrule
\checkmark & & &21.45 &0.587 &7.96 &25.56 &0.770 &5.80 &0.313 &85.81 &87.96 &0.742 \\
\rowcolor{lightgreen} \checkmark &\checkmark & &\textbf{22.67} &\textbf{0.667} &\underline{4.17} &\underline{26.78} &\underline{0.818} &\underline{2.20} &\textbf{0.180} &\underline{91.39} &\underline{91.84} &\textbf{0.382} \\
\checkmark &\checkmark &\checkmark &\underline{22.65} &\textbf{0.667} &\textbf{4.15} &\textbf{26.97} &\textbf{0.821} &\textbf{2.19} &\textbf{0.180} &\textbf{91.67} &\textbf{93.03} &\underline{0.389} \\
\bottomrule
\end{tabular}
\caption{\textbf{[WOD]} Input modality ablations. $^\dagger$ denotes non-sky region. \label{tab:ablations_fusion}}
\end{table}
We perform ablations on backbone design, the multi-modal setting, and instance
learning. For efficiency, all ablations are on WOD and use a reduced training
schedule (0.5$\times$ steps and batch size).

\paragraph{Backbone Ablations} To justify our ViT and PTv3-based backbone
design, we ablate with the backbones used in STORM~\cite{yang2025storm} and
Flux4D~\cite{wang2025flux4d}. We replace our entire backbone with STORM's
cross-time ViT backbone that directly reasons over 2D image-view tokens.
Alternatively, we replace our PTv3 with the 3D sparse-convolution UNet used in
Flux4D, while keeping our multi-modal ViT feature extractor. As shown in
Table~\ref{tab:ablations-backbone}, our method outperforms both backbones in
almost all metrics. Cross-time ViT is slightly better on full image PSNR, but is
noticeably worse on dynamic PSNR and flow angles. SparseConvUNet performs worse
than PTv3 for reasoning on sparse multi-modal inputs.

\paragraph{Input Modality Ablations} Table~\ref{tab:ablations_fusion} ablates
our use of multi-modal inputs. We start with the image-only setting, and then
add the LiDAR depth and availability maps as input, which is our main
formulation. The third row further shows the results where we additionally feed
image-feature-decorated LiDAR points as input to the PTv3-based backbone. The
image-only model result highlights the importance of LiDAR inputs for better 4D
reconstruction, while the additional LiDAR point input gives a marginal
performance gain at a higher computational cost.

\begin{wraptable}{r}{0.5\textwidth}
\vspace{-12pt}
\centering\small
\setlength{\tabcolsep}{4pt}
\begin{tabular}{lcccrr}\toprule
Method & Init & $\mathcal{L}_{\text{smooth}}$ & $\mathcal{L}_{\text{recon}}$ & mPrec $\uparrow$ &mRec$\uparrow$ \\\midrule
$M_1$ & \checkmark & &  & 51.03 &71.43  \\
\midrule
$M_2$ & \checkmark &\checkmark & & +17.77 &\cellcolor{red!20}-19.42 \\
$M_3$ & \checkmark && \checkmark & +0.83 &+1.34 \\
$M_4$ &  &\checkmark & \checkmark & \cellcolor{red!20}-23.50 &-3.18  \\
\rowcolor{lightgreen} $M_5$ & \checkmark & \checkmark & \checkmark & +2.37 &+2.80  \\
\bottomrule
\end{tabular}
\caption{Instance ablations. $M_2$--$M_5$ show $\Delta$ w.r.t.\ $M_1$. \label{tab:ablation-instance}}
\vspace{-20pt}
\end{wraptable}

\paragraph{Instance Learning Ablations} Table~\ref{tab:ablation-instance}
ablates our instance learning module. $M_1$ is the DBSCAN baseline without any
instance learning. $M_2$ aims to learn only with the smoothness loss, which
collapses to a degenerate under-decomposing solution that assigns all spatially
close 3DGS to the same instance, resulting in high precision but low recall.
$M_3$ learns only with the 4D reconstruction loss through the instance token
velocities, and it achieves a small gain over the initialization, suggesting
that the 4D reconstruction-based self-supervision signal is helpful, but $M_5$
shows that it is the best when combined with the smoothness loss. Finally, $M_4$
initializes the instance tokens with the simple Farthest Point Sampling
heuristic~\cite{gonzalez1985clustering} instead of DBSCAN, indicating the
importance of initialization.

\section{Limitations}
\methodname achieves significant improvements on dynamic scene reconstruction
and pioneers a learnable approach to obtain decomposable scene representations.
However, several limitations remain: (1) complex (\emph{e.g.} non-linear) object
motions cannot be modeled by our constant-velocity motion model;
(2) our decomposition relies on motion
cues, meaning it cannot decompose static objects; (3) our backbone operates on
all input observations aggregated across time, preventing seamless long-horizon
reconstruction due to memory constraints. These remain as exciting future directions to address.

\section{Conclusion}
We present \methodname, a self-supervised, generalizable model for
reconstructing large-scale driving scenes from multi-modal sensory inputs. By
processing a unified spatio-temporal representation with 3D Point Transformers,
our framework achieves superior reconstruction quality and scene flow
estimation, highlighting the importance of our 3D architectural design.
Furthermore, we pioneer a self-supervised approach to learn decomposable scene
reconstructions in the feed-forward setting, demonstrating that standard
reconstruction signals can
improve dynamic instance segmentation.
Overall, this work provides important architectural insights for 4D
reconstruction, and establishes a foundational step towards learnable
object-centric scene decomposition.

\ack We sincerely thank our anonymous reviewers for their thoughtful reviews and feedback. We also
thank Yun Chen and Jiawen Chen for helpful discussions in the early stage of this paper, and the rest of the Waabi team for their
valuable assistance and support.

\bibliographystyle{plain}
\bibliography{ref}

\newpage
\appendix
\section*{Appendix}

In the appendix, we first provide more method details and implementation details. Then, we provide additional details about the experimental setups, metrics, and additional evaluation results that were not included in the main paper due to space limit. Finally, we provide more qualitative results.

\section{Method Details}

\subsection{4D Reconstruction Stage}
We hereby provide more details about the 4D reconstruction backbone. Our
multi-modal feature extractor ViT first applies a downsampling 2D convolution
with stride size $p$ to the input image, which gives us a feature map of size
$\frac{H}{p} \times \frac{W}{p} \times C$. We then add learnable positional
encodings based on the image patch locations. We adopt a ViT-S with feature
dimension 384 and 6 attention heads, and apply 12 layers of self-attention to
the input features. We use $p = 4$ for WOD and $p = 8$ for PandaSet. Our
parallel MLP decoders consist of two layers with the GELU activation function.
Each MLP decodes $p \times p$ values from each image token, which get reshaped
to the input image resolution for depth maps, sky masks and image features. We
additionally apply the Sigmoid function on top of the sky logits to obtain the
soft binary sky masks. During the feature lifting process, we use the
ground-truth sky masks during training, and we apply a threshold of 0.5 to
binarize the predicted sky masks during inference.

For all point transformers, we use the standard implementation of
PTv3~\cite{wu2024ptv3} (\url{https://github.com/pointcept/pointtransformerv3}).
For the 3D point transformer on lifted foreground pixels, we set the grid size
to 0.1m, feature dimensions to 128, stride size to 2, and use 4 encoder stages
and 3 decoder stages with patch size 128. For the sky point transformer, we set
the grid size to 0.1m, feature dimensions to 64, stride size to 2, and use 3
encoder stages and 2 decoder stages with patch size 128.

For the sky dome, we initialize a Fibonacci sphere with radius 400m and $600^2$
samples. We project the template points into the images, and take the rgb color
from the earliest image that has a valid projection in the sky region defined by
the sky mask.

For the foreground Gaussian MLP decoders, we use a linear layer to directly
output Gaussian parameters for each point feature. For the sky Gaussians, the
sky PTv3 directly outputs the Gaussian parameters in the last layer.

\begin{figure*}
    \includegraphics[width=\linewidth]{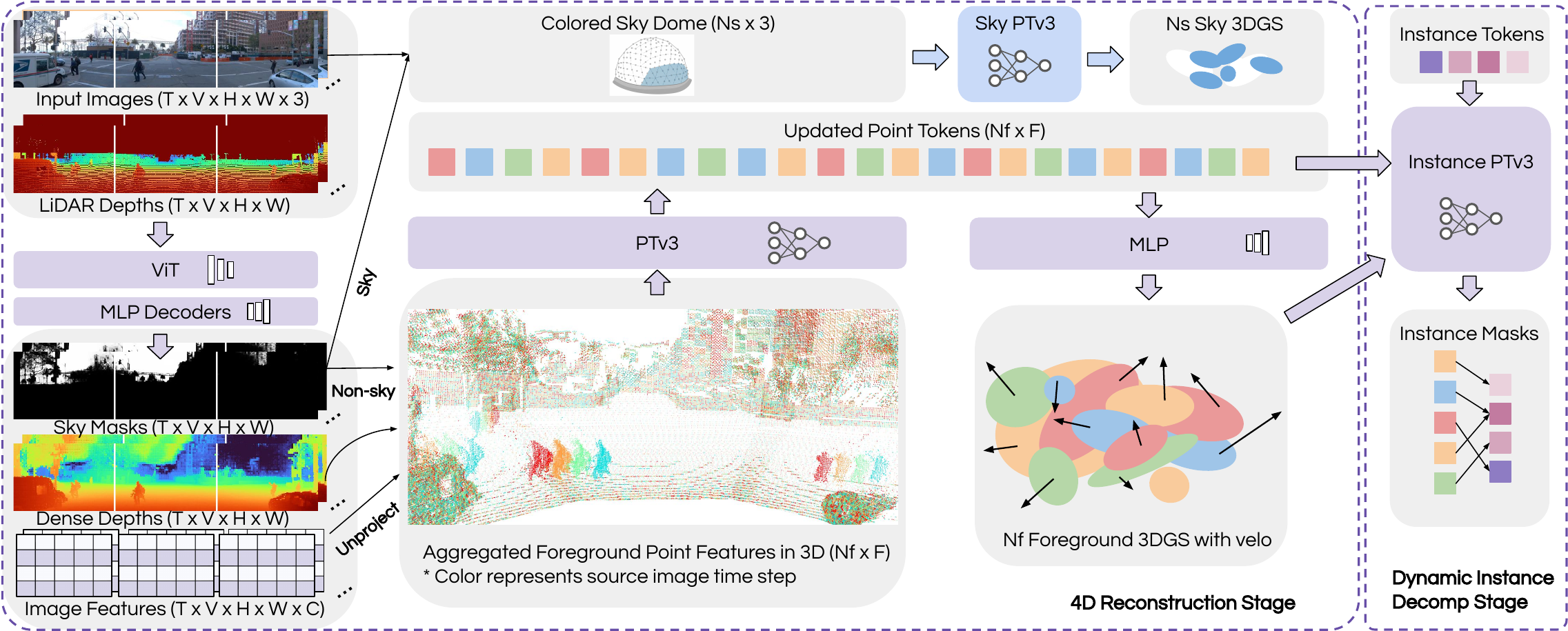}
    \caption{ Overview of \methodname. In the 4D reconstruction stage, given
    multi-view images and LiDAR depths over $T$ source timestamps, we use a
    vision transformer to predict dense depths, sky masks and image features. We
    then lift and aggregate foreground non-sky image features from all frames
    (colors represent input image times), and use a 3D point transformer to
    output foreground 3DGS. A parallel sky point transformer processes the sky
    region. The dynamic instance decomposition stage then learns to associate
    each dynamic 3DGS primitive to an instance token.}
    \label{fig:method-full}
\end{figure*}

A full overview of the method is illustrated in Figure~\ref{fig:method-full},
which contains the sky branch as well.

During rendering, we combine all foreground Gaussians and sky Gaussians together
to render RGB color maps. We only use the foreground Gaussians to render depths.

\subsection{Dynamic Instance Decomposition Stage}

We set the velocity filtering threshold to $\tau = 1.0$. We use a lightweight
instance point transformer with grid size 4cm, 128 feature dimensions, 256 patch
size, and 8 PTv3 blocks without downsampling or upsampling. We cap the max
number of instance tokens to 200, using farthest point sampling to subsample. We
set $\lambda_{\text{spatial}}$ to 0.1. For DBSCAN we adopt the hierarchical
DBSCAN implementation~\cite{campello2015hierarchical}, and we set min\_samples
to 5.

\subsection{Self-Supervised Training Objectives}

\paragraph{Dynamic Instance Decomposition Supervision} For instance-based
velocity assignment, we use a weight $w_{i, j}$ to indicate which token velocity
each Gaussian $i$ should take. A linear combination based on similarity scores
$s_{i, j}$ would yield a soft assignment over instance tokens, while a direct
argmax would not be differentiable with respect to the full similarity matrix.
Therefore, we use a Straight-Through Estimator (STE)~\cite{bengio2013ste} over
the softmax of similarity scores. Let $\mathbf{s}_i \in \mathbb{R}^M$ be the
vector of logits for Gaussian $i$. The discrete assignment vector
$\mathbf{w}_{i}$ is formulated as:
\begin{align} \mathbf{w}_{i}^{\text{soft}} &= \text{softmax}(\mathbf{s}_i) \\
    \mathbf{w}_{i}^{\text{hard}} &= \text{one\_hot}(\arg\max(\mathbf{s}_i)) \\
    \mathbf{w}_{i} &= \mathbf{w}_{i}^{\text{hard}} +
\mathbf{w}_{i}^{\text{soft}} - \text{sg}(\mathbf{w}_{i}^{\text{soft}})
\end{align} where $\text{sg}(\cdot)$ denotes the stop-gradient operator. As a result,
during the forward pass, each Gaussian $i$ would only take the velocity of the
instance token with the highest similarity score, while during the backward
pass, the gradients would be back-propagated to all instance tokens based on the
soft assignment weights.

\paragraph{Hyperparameters} In practice, we set $\lambda_{\text{v-reg}} =
0.005$, $\lambda_{\text{opacity}} = 0.1$, $\lambda_{\text{sky}} = 0.02$,
$\lambda_{\text{mde}} = 0.02$. For the smoothness loss, we set
$\lambda_{\text{smooth}} = 0.0001$, and the thresholds $\tau_{\text{dist}} =
0.3$ and $\tau_{\text{vel}} = 3.0$. We use the same hyperparameters for both WOD
and PandaSet.

\paragraph{Training Details} On WOD, following STORM~\cite{yang2025storm}, we
train with 8x downsampled images with the same training schedule of effective
batch size 64 for 100k iterations. We use the AdamW optimizer with a learning
rate of 1e-4 and a weight decay of 5e-3. We apply learning rate warm up for the
first 2k iterations and a cosine learning rate schedule with the minimum
learning rate of 1e-5. We apply gradient checkpointing during our training, and
we train on 64 A10G GPUs. On PandaSet, we train with a batch size of 32 for 40k
iterations. Since Flux4D evaluates on the full resolution images, we take 4x
downsampled images with $270\times 480$ as input resolution and render the
Gaussians at the full $1080 \times 1920$ resolution for supervision.

\section{Experiment Details}

\subsection{Experimental Setup Details}
Our evaluation of 4D scene reconstruction quality focuses on the
\emph{self-supervised} and \emph{generalizable} setting, comparing against SoTA
methods STORM~\cite{yang2025storm} and Flux4D~\cite{wang2025flux4d}. STORM
mainly conducts experiments on the Waymo Open Dataset~\cite{sun2020waymo} (WOD)
with sparse input frames, while Flux4D primarily evaluates on dense input frames
on PandaSet~\cite{xiao2021pandaset}. To showcase that \methodname is robust to
both input frame densities, we evaluate with STORM's setting on WOD and Flux4D's
setting on PandaSet.

The Waymo Open Dataset~\cite{sun2020waymo} contains 1000 20-second sequences:
798 for training and 202 for validation. We strictly follow STORM for the
experimental setup and metrics. We use the 10Hz 360$^\circ$ LiDAR and three
frontal cameras at an 8$\times$ downsampled resolution (160×240). We conduct
training and evaluation on 2-second clips, which consist of 20 frames. For each
clip, we use frame 0, 5, 10, and 15 as input frames, and evaluate on remaining
frames with PSNR, SSIM and Depth RMSE as metrics for both full images and
dynamic regions. To evaluate 3D flow, we report End-Point-Error (EPE) in 3D
(EPE3D), $\mbox{Acc}_5$, $\mbox{Acc}_{10}$, and flow angle
errors~\cite{li2021neural, yang2025storm} on the input context frames.

PandaSet~\cite{xiao2021pandaset} contains 103 8-second sequences and strictly
following Flux4D, we use 93 sequences for training and 10 for validation. We use
the front camera and the 360$^\circ$ LiDAR. We conduct training and evaluation
on 1.5-second clips where the input frames are frame 0, 2, 4, 6, 8, 10 and
evaluation is on frame 1, 3, 5, 7, 9 for interpolated novel views and frame
11-15 for extrapolated novel views. Different from STORM's setting, here the
input frames are closer in time and the evaluation is performed with the full
resolution ($1080\times1920$) images. Following~\cite{wang2025flux4d}, we report
PSNR, SSIM, Depth MAE and Velocity RMSE for both full images and dynamic
regions.

\subsection{Dynamic Instance Decomposition Metrics}
We construct the ground-truth 2D dynamic instance masks as follows: (1) for each
image under evaluation, we first project all associated LiDAR points at the same
timestamp to the image, which gives us a LiDAR-point availability mask
$\mathbf{M}_{avail} \in \{0, 1\}^{H\times W}$; (2) we then take the LiDAR points
inside all object bounding boxes, and project them to the image to create a set
of instance masks $\mathbf{M}_{inst} \in \{0, 1, \ldots, N\}^{H\times W}$, where
$N$ is the number of instances in the image, and 0 represents not associated to
a dynamic instance. Note that since not all objects are dynamic, we further
define which ground-truth objects should be ignored. If a ground-truth instance
has very small velocity (with velocity magnitude under 1m/s), we mark it as
ignore. If a ground-truth instance has too few valid pixels ($\le 16$) in the 2D
instance mask, we also mark it as ignore.

For our predicted dynamic Gaussians with instance IDs, we render the 2D
predicted instance mask as follows. For each Gaussian, we construct a feature
vector $\in\mathbb{R}^M$, where $M$ is the total number of predicted dynamic
instances. If the Gaussian is static, we assign this feature vector to all
zeros. Otherwise, we assign the feature vector with a one-hot encoding based on
its instance ID. We then render the Gaussian primitives with these feature
vectors to the image plane, which gives us a rendered instance mask
$\mathbf{M}_{pred} \in \mathbb{R}^{H\times W \times M}$. We take the argmax over
the feature dimension to get the final predicted instance mask
$\mathbf{M}_{pred} \in \{0, 1, \ldots, M\}^{H\times W}$, where 0 represents
static Gaussians that are not associated to any dynamic instance. If the max of
the rendered feature vector is under a certain threshold (0.1), we also mark the
pixel as static with instance ID 0.

We evaluate on all pixels that are marked as 1 in the LiDAR availability mask.
In other words, for each predicted instance $k$, we only consider the pixels
where $\mathbf{M}_{avail}(i, j) = 1 \wedge \mathbf{M}_{pred}(i, j) = k$. For
each ground-truth instance, as the instance mask is created from LiDAR points
directly, using the $\mathbf{M}_{inst}$ alone is sufficient to find all valid
pixels associated to each instance.

We conduct two rounds of matching between ground-truth instances and predicted
instances. In the first round of matching, we consider ground-truth instances
that are not marked as ignore. For each non-ignore ground-truth instance $i$ and
predicted instance $j$, we compute the intersection-over-union (IoU) overlap of
their available pixels in the image. We then use the Hungarian algorithm to find
the optimal matching between ground-truth and predicted instances based on the
IoU scores, and we consider a predicted instance as a true positive if its IoU
with the matched ground-truth instance is over a threshold (we consider
thresholds 0.1, 0.3, 0.5). In the second round of matching, we consider all
valid ground-truth actors that are marked as ignore and match them with the
remaining unmatched predicted instances using the same Hungarian matching
process. The number of true positives $P$ comes from the first round of
matching. The number of matched ignores comes from the second round of matching,
which we denote as $Q$. The precision is then computed as $\frac{P}{M-Q}$, where
$M$ is the total number of predicted instances. The recall is computed as
$\frac{P}{N-Q'}$, where $N$ is the total number of ground-truth instances and
$Q'$ is the total number of ground-truth ignore instances.

Following the flow metrics in STORM~\cite{yang2025storm}, we evaluate the
instance metrics on all input frames. We report the precision and recall under
different IoU thresholds (0.1, 0.3, 0.5) and report the average precision and
average recall across all thresholds. We report the metrics only on frames with
at least one valid ground-truth instance, and we report the average metrics
across all valid frames.

For 3D segmentation metrics, the process is similar except how we construct
ground-truth 3D segmentation labels and predicted 3D instance masks. Since we
only use three front cameras, we only consider LiDAR points that are visible in
these camera frustums, by projecting them to each camera and only consider
points with projected depth > 0.5m in at least one of the cameras. We assign
each LiDAR point a ground-truth instance ID only if it is both inside a labelled
cuboid and not part of the ground. We set the point to ignore if the
ground-truth instance is static. For each LiDAR point, we then assign its
predicted instance ID by considering 10 nearest 3DGS primitives, and for each
3DGS, we compute the opacity at the query LiDAR point with the full anisotropic
density $\text{density}_i(\mathbf{x}) = \text{opacity}_i \cdot
\exp\Big(-\frac{1}{2} (\mathbf{x}-\boldsymbol{\mu}_i)^\top
\boldsymbol{\Sigma}_i^{-1} (\mathbf{x}-\boldsymbol{\mu}_i)\Big)$. We then assign
the point the instance ID of the max-density Gaussian if the density is
above a certain threshold (0.05), and compute the 3D point-based IoU for
evaluation.

\subsection{Model Size}
We compare the model size and inference speed of our method with
STORM~\cite{yang2025storm} and Flux4D~\cite{wang2025flux4d}. For model size, we
compare the number of parameters in the 4D reconstruction model. STORM has
100.6M training parameters, Flux4D has 4.29M training parameters, and ours has
41.13M training parameters.

\subsection{Inference Speed and Memory Scaling}
\begin{wraptable}{r}{0.5\textwidth}
\vspace{-12pt}
\centering\small
\setlength{\tabcolsep}{4pt}
\begin{tabular}{lcccr}\toprule
 & \multicolumn{2}{c}{STORM} & \multicolumn{2}{c}{STRIDE} \\
\# Ctx & Inf.(ms) & Mem.(GB) & Inf.(ms) & Mem.(GB) \\
 \midrule
1 & 42 & 0.7 &  142 &  1.4 \\
4 & 313 & 2.0 &  486 &  4.9 \\
8 & 1125 & 3.7 &  953 &  9.2 \\
12 & 2454 & 4.9 &  1430 &  13.5 \\
\bottomrule
\end{tabular}
\caption{Runtime and memory comparisons. \label{tab:runtime}}
\vspace{-10pt}
\end{wraptable}
Our PTv3 model leverages local patch-based attention, which offers improved
runtime efficiency compared to fully-connected attention transformers, employed
by STORM. We benchmark the inference speed of a single forward pass in the
sparse-input WOD setting on a single NVIDIA A6000 GPU with a batch size of 1.
Note the forward pass ends at 3DGS generation, not including rendering. We
measure runtime and memory across different numbers of input context frames.
The results are shown in Table~\ref{tab:runtime}. Here we observe that inference
speed scales quadratically with the number of input context frames in STORM. On
the other hand, the scaling is linear for our PTv3 backbone. Memory scaling is
linear for both, and higher in STRIDE by design, as it is able to maintain more
fine-grained activations throughout the network to yield superior reconstruction
quality.

\subsection{Backbone Ablations Setting}
Since STORM's backbone has 100M parameters while our model has 41M parameters,
in the backbone ablation for fair comparison we reduced the ViT channel size
from 768 to 512, and number of attention heads from 12 to 8, resulting in 43M
model parameters. We additionally modified the original Flux4D backbone to
increase the depth and feature dimensions of the SparseConvUNet model, resulting
in 42M model parameters. For all 4D reconstruction ablation experiments, we
halve both the batch size and the training iterations for efficiency. We keep
the rest of the training settings (e.g., learning rate, optimizer, and loss
weights) the same as the main \methodname model.

\subsection{Instance Learning Ablations}
\begin{table}[!htp]\centering\small
\setlength{\tabcolsep}{4pt}
\begin{tabular}{lcccrrrrrrrr}\toprule
&&&&\multicolumn{4}{c}{Precision @ IoU} &\multicolumn{4}{c}{Recall @ IoU} \\\cmidrule(lr){5-8}\cmidrule(lr){9-12}
\multirow{-2}{*}{Method}& \multirow{-2}{*}{Init} &\multirow{-2}{*}{$\mathcal{L}_{\text{smooth}}$} & \multirow{-2}{*}{$\mathcal{L}_{\text{recon}}$} & Mean$\uparrow$ &0.1$\uparrow$ &0.3$\uparrow$ &0.5$\uparrow$ &Mean$\uparrow$ &0.1$\uparrow$ &0.3$\uparrow$ &0.5$\uparrow$ \\\midrule
$M_1$ & \checkmark & &  & 51.03 &58.27 &52.29 &42.54 &71.43 &82.62 &72.30 &59.39 \\
$M_2$ & \checkmark &\checkmark & & 68.80 &86.00 &72.16 &48.24 &52.01 &60.81 &54.42 &40.81 \\
$M_3$ & \checkmark && \checkmark & 51.86 &60.49 &53.74 &41.36 &72.77 &85.24 &75.49 &57.57 \\
$M_4$ &  &\checkmark & \checkmark & 27.53 &34.90 &29.84 &17.84 &68.25 &86.67 &76.48 &41.59 \\
\rowcolor{lightgreen} $M_5$ & \checkmark & \checkmark & \checkmark & 53.40 &62.03 &55.33 &42.84 &74.23 &85.33 &77.23 &60.13 \\
\bottomrule
\end{tabular}
\caption{\textbf{[WOD]} Ablations on different components of the learned instance decomposition module. \label{tab:ablation-instance-full}}
\end{table}
Due to space constraints in the main paper, we only report the mean precision
and recall of different rows. Table~\ref{tab:ablation-instance-full} shows the
full results including precision and recall under different IoU thresholds,
which draw the same conclusions as the main paper.

\subsection{DBSCAN Initialization Ablations}
\begin{wraptable}{r}{0.5\textwidth}
\vspace{-12pt}
\centering\small
\setlength{\tabcolsep}{4pt}
\begin{tabular}{lcccr}\toprule
 & \multicolumn{2}{c}{DBSCAN} & \multicolumn{2}{c}{STRIDE} \\
\# Cluster & mPrec & mRecall & mPrec & mRecall \\
 \midrule
40 & 33.3 & 60.5 &  70.4 &  62.2 \\
10 & 51.0 & 71.4 &  53.4 &  74.2 \\
3 & 69.6 & 58.7 &  69.8 &  59.0 \\
\bottomrule
\end{tabular}
\caption{Ablation on DBSCAN initialization. \label{tab:ablations-dbscan-init}}
\vspace{-10pt}
\end{wraptable}

DBSCAN provides the initial proposals used to initialize the instance tokens,
which are subsequently refined by our learnable decomposition module. To
evaluate sensitivity to this initialization, we conducted additional experiments
by varying the DBSCAN parameters to produce different levels of decomposition on
our WOD evaluation set. The results are shown in
Table~\ref{tab:ablations-dbscan-init}. At the recall-optimal DBSCAN setting (row
2), STRIDE consistently improves both precision and recall. The improvement is
much larger under the more fragmented initialization (row 1), where mPrecision
increases from 33.3 to 70.4 while mRecall also improves from 60.5 to 62.2,
showing that instance learning effectively suppresses redundant tokens and
consolidates over-segmented proposals. Row 3 is an extreme under-decomposed
setting with only three median clusters, where DBSCAN recall has already dropped
from 71.4 to 58.7. Although STRIDE is not designed to split merged proposals, it
remains stable and yields slight improvements over DBSCAN in both precision and
recall in this challenging setting. Overall, STRIDE is robust across variations
in initialization and is particularly effective at refining over-decomposed
proposals. 

\subsection{Instance Learning Hyperparameter Ablations}
\begin{wraptable}{r}{0.5\textwidth}
\vspace{-12pt}
\centering\scriptsize
\setlength{\tabcolsep}{4pt}
\begin{tabular}{llllcccr}\toprule
$\tau_{\text{dist}}$ & $\tau_{\text{vel}}$ &  $\lambda_{\text{spatial}}$ & $\lambda_{\text{smooth}}$ & mPrec & mRecall \\\midrule
0.5 & 3.0 & 0.1 & 1e-4 &  53.3 &  73.6 \\
1.0 & 3.0 & 0.1 & 1e-4 &  52.9 &  74.0 \\
\midrule
0.3 & 1.0 & 0.1 & 1e-4 &  54.1 &  73.7 \\
0.3 & 5.0 & 0.1 & 1e-4 &  53.6 &  73.4 \\
\midrule
0.3 & 3.0 & 0.0 & 1e-4 &  36.1 &  58.4 \\
0.3 & 3.0 & 1.0 & 1e-4 &  52.7 &  74.4 \\
\midrule
0.3 & 3.0 & 0.1 & 1e-5 & 52.9 &  73.0 \\
0.3 & 3.0 & 0.1 & 1e-3 &  63.2 &  64.0 \\
\midrule
0.3 & 3.0 & 0.1 & 1e-4 & 53.4 &  74.2 \\
\bottomrule
\end{tabular}
\caption{Ablation on instance hyperparameters. \label{tab:ablations-instance-hyperparameter}}
\vspace{-10pt}
\end{wraptable}

We ablated several key hyperparameters used during instance learning, specifically
the distance threshold $\tau_{\text{dist}}$ and the velocity threshold $\tau_{\text{vel}}$
used in the smoothness loss, the spatial weight $\lambda_{\text{spatial}}$ used to anchor
the similarity scores, and the weight $\lambda_{\text{smooth}}$ for the smoothness loss.
Table~\ref{tab:ablations-instance-hyperparameter} shows the results when we vary each of 
these hyperparameters, and the last row reflects the default setting used in our main experiments.
The table shows the method is generally not very sensitive to $\tau_{\text{dist}}$ and
$\tau_{\text{vel}}$, as with varying values they still outperform the DBSCAN initialization.
The ablation shows that spatial weight is important, as setting it to zero leads to a
significant drop in both precision and recall, while increasing it to 1.0 has similar performance
as the default 0.1. In addition, varying smoothness loss weight shows a similar trend as
the ablation study in Table~\ref{tab:ablation-instance-full}. With a lower smoothness loss weight (1e-5),
supervision is more dominated by the reconstruction loss; the performance drops compared to
the default setting but is still better than using reconstruction loss alone
($M_3$ in Table~\ref{tab:ablation-instance-full}). On the other hand, increasing the smoothness
loss weight to 1e-3 gives more power to the smoothness loss, leading to higher precision but
lower recall, which matches well with $M_2$ in Table~\ref{tab:ablation-instance-full}.

\section{Additional Qualitative Results}

\FloatBarrier
\begin{figure}[h!]
	\includegraphics[width=\linewidth]{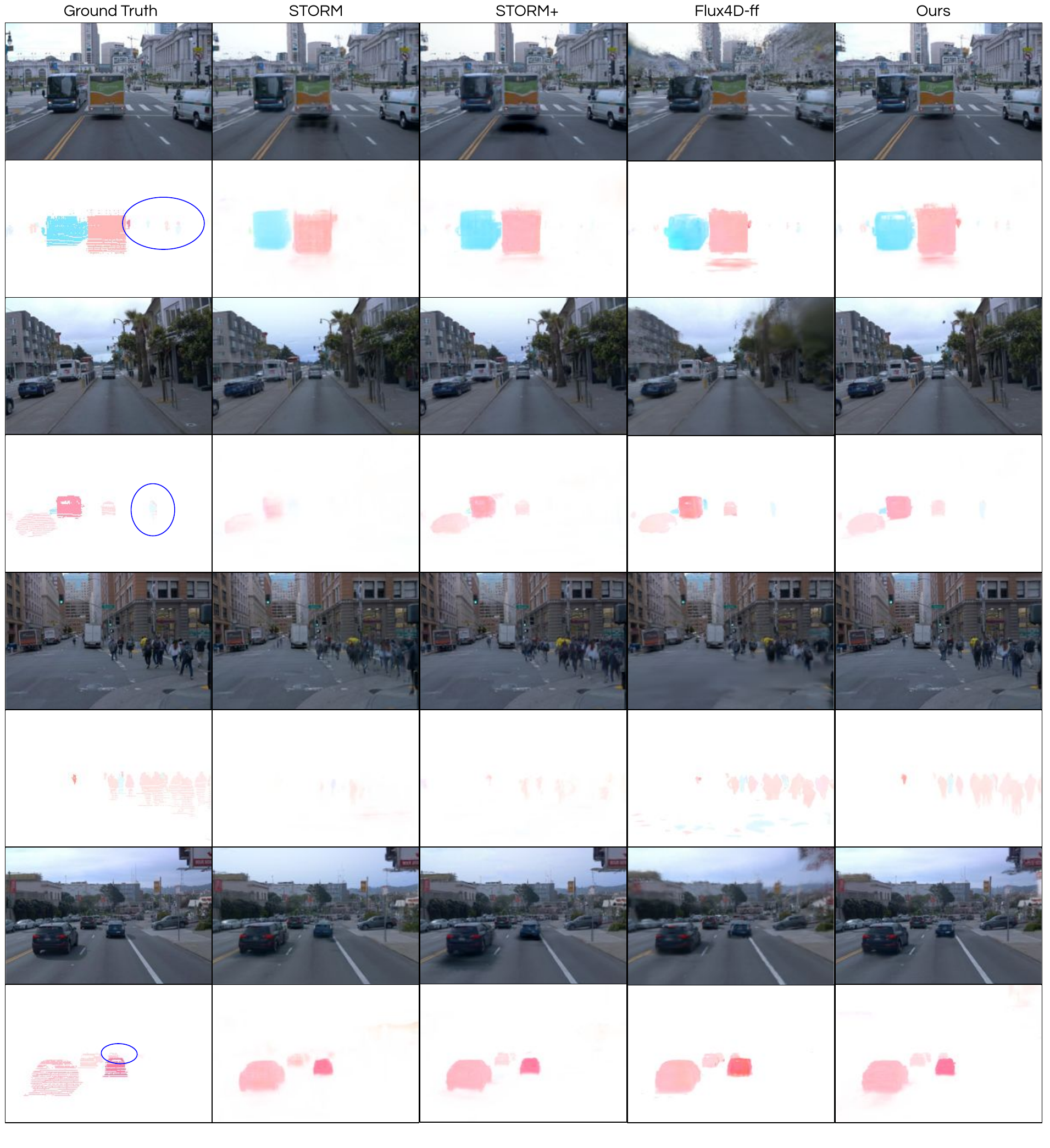}
	\caption{ Qualitative comparisons of rendered RGB and flow images against
		SoTA. Our method has better image quality in dynamic regions, and
		produces more accurate flows. Flow color hues represent flow directions,
		and flow color intensities represent flow magnitudes. Our gains are more
		apparent for smaller objects, slower objects, and/or faraway objects.}
	\label{fig:qual-4d-recon-supp1}
\end{figure}

\begin{figure*}
	\includegraphics[width=\linewidth]{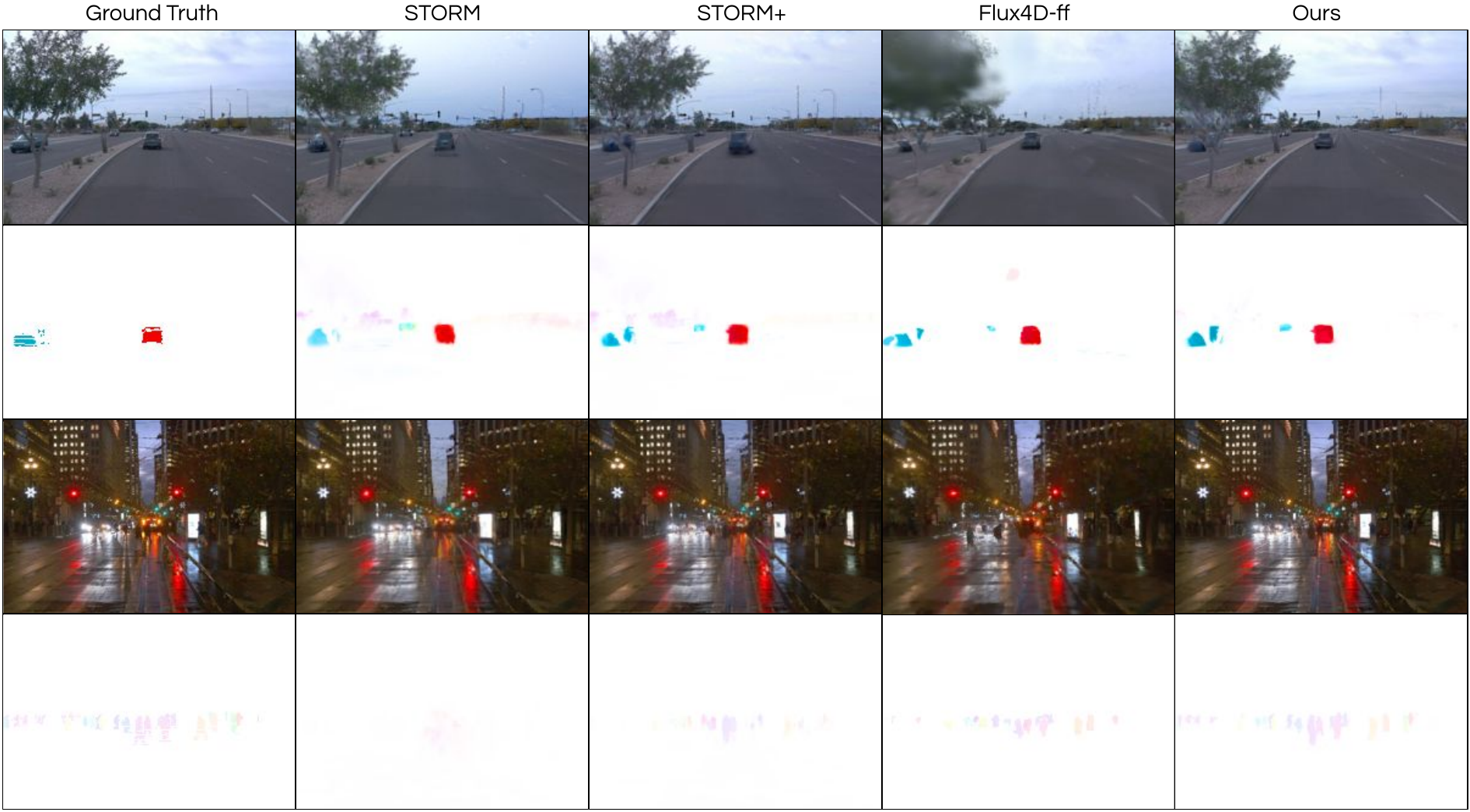}
	\caption{ Qualitative comparisons of rendered RGB and flow images against
		SoTA. Our method has better image quality in dynamic regions, and
		produces more accurate flows. Flow color hues represent flow directions,
		and flow color intensities represent flow magnitudes. We have better
		reconstruction quality in the dynamic regions. In the challenging
		nighttime scene, we successfully reconstruct the flows of many
		pedestrians, while the image-only STORM fails to detect any. This
		example highlights the importance of using LiDAR.}
	\label{fig:qual-4d-recon-supp2}
\end{figure*}

\begin{figure*}
	\includegraphics[width=\linewidth]{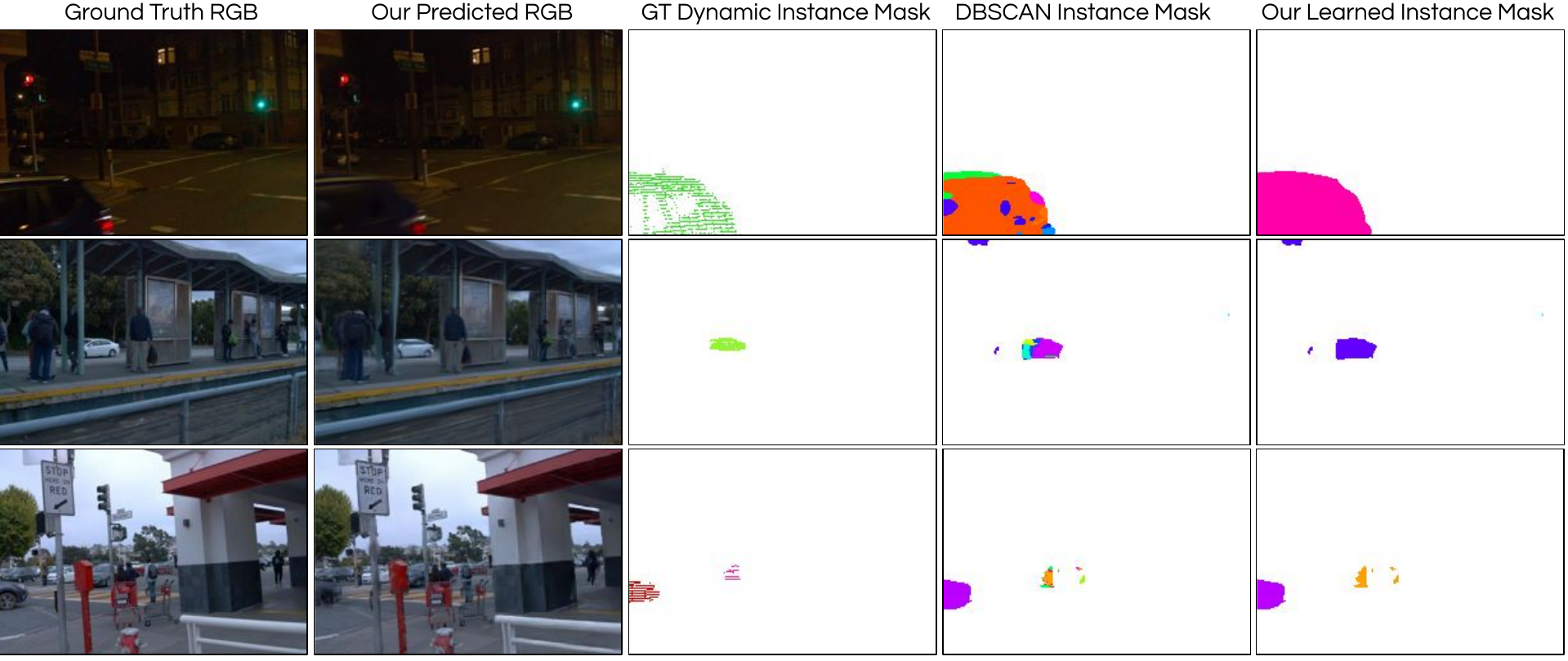}
	\caption{ Qualitative examples of instance decomposition results. Our learned approach successfully improved over the clustering-based approach, which suffers from over-decomposition from noisy flow predictions and partial observations of actors. The learned approach can leverage motion cues and spatial priors to group the primitives into more complete instances.}
	\label{fig:qual-instance-supp1}
\end{figure*}

\begin{figure*}
	\includegraphics[width=\linewidth]{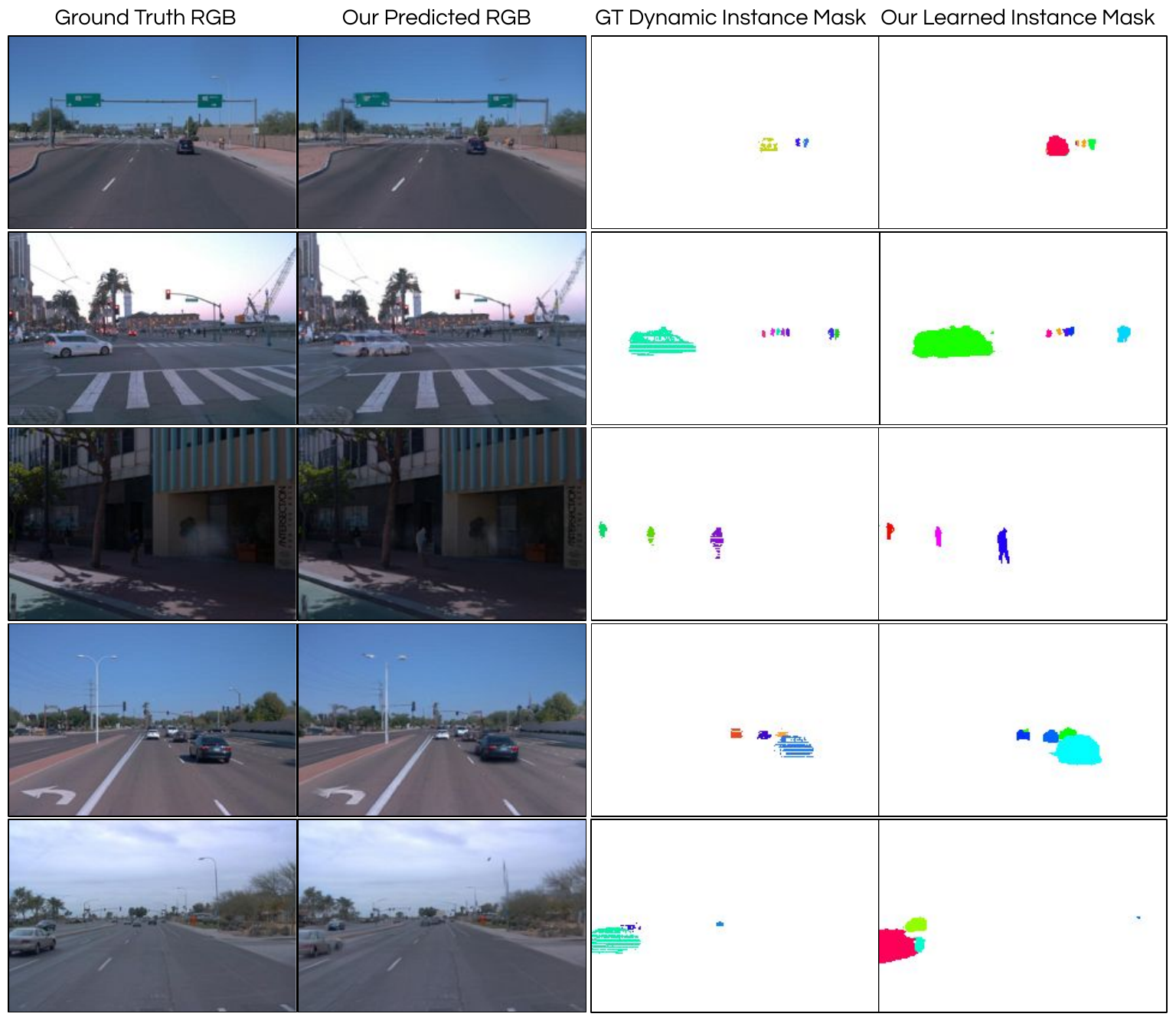}
	\caption{ Qualitative examples of our instance decomposition results. General qualitative results randomly chosen from the validation set show that our method can successfully decompose dynamic instances in various scenes. Some failure cases are also observed. For example, in the second row, we group the two pedestrians on the right together, which is likely due to their proximity and similar motion. In the last row, there is a slight over-decomposition on the red car.}
	\label{fig:qual-instance-supp2}
\end{figure*}

\begin{figure*}
	\includegraphics[width=\linewidth]{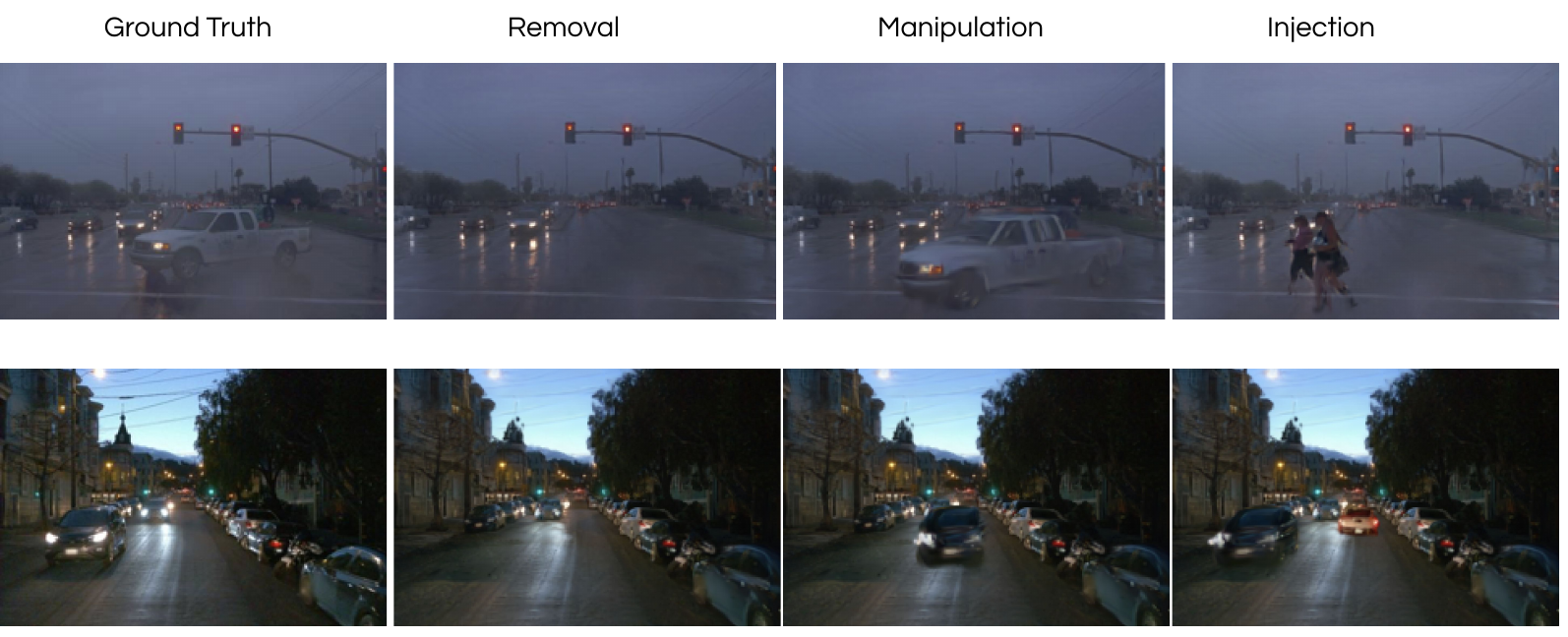}
	\caption{ Qualitative examples of scene editing results for actor removal, manipulation and new actor injection.}
	\label{fig:qual-scene-edit-supp1}
\end{figure*}

\paragraph{4D Reconstruction} We provide additional qualitative comparisons of
the rendered RGB and flow images against SoTA methods in
Fig.~\ref{fig:qual-4d-recon-supp1} and Fig.~\ref{fig:qual-4d-recon-supp2}.

\paragraph{Dynamic Instance Decomposition} We provide additional qualitative
examples of the instance decomposition results in
Fig.~\ref{fig:qual-instance-supp1}. We additionally randomly select a few
qualitative examples and present them in Fig.~\ref{fig:qual-instance-supp2}, which
show general success and failure cases of our method. 

\paragraph{Scene Editing} We provide additional qualitative examples of the
scene editing results in Fig.~\ref{fig:qual-scene-edit-supp1}. With our dynamic
instance decomposition capability, we can easily remove objects from the scene,
change their placements, and inject new object instances (borrowed from other
scenes) into the scene. These editing capabilities are crucial for simulation
and downstream autonomy applications.

\section{Broader Impact}
\methodname is a self-supervised, generalizable, and decomposable 4D reconstruction method for dynamic driving scenes. Its ability to model dynamic urban environments from multi-modal sensory inputs without manual annotations makes it useful for downstream tasks such as reactive simulation. Additionally, \methodname supports object-centric decomposition, enabling scene editing operations such as actor removal, manipulation, and injection, which may help generate diverse safety-critical scenarios for autonomy development. Creating digital twins of real-world locations may raise privacy concerns. Additionally, our system may exhibit unstable performance or unintended behavior on different datasets, particularly when sensory data are sparse, noisy, or out of distribution. Its predicted flow and decompositions may also be imperfect, which could lead to inaccurate or misleading outcomes if directly used by downstream systems without validation.

\section{Licenses of Assets}
\label{sec:license}
We summarize the licenses and terms of use for all assets (datasets, software, code) in Table~\ref{tab:license}.
In this paper, we use the WOD dataset for final academic benchmarking purposes only.

\begin{table}[htbp!]
	\centering
	\resizebox{0.8\textwidth}{!}{
		\begin{tabular}{l l l}
			\toprule
			\textbf{Assets} & \textbf{License} & \textbf{URL} \\
			\midrule
			\textit{Datasets} \\
			PandaSet~\cite{xiao2021pandaset} & CC BY 4.0 & \url{https://scale.com/open-av-datasets/pandaset} \\
			WOD~\cite{sun2020waymo} & Custom & \url{https://waymo.com/open/terms/} \\
			\midrule
			\textit{Codebases} \\
			Point Transformer V3~\cite{wu2024ptv3} & MIT & \url{https://github.com/Pointcept/PointTransformerV3} \\
			gsplat~\cite{ye2025gsplat} & Apache-2.0 & \url{https://github.com/nerfstudio-project/gsplat} \\
			\midrule
			\multicolumn{3}{l}{\textit{Baseline Codebases (Comparison purposes only)}} \\
			STORM~\cite{yang2025storm} & NVIDIA License & \url{https://github.com/NVlabs/GaussianSTORM} \\
			Flux4D~\cite{wang2025flux4d} & N/A & \url{https://waabi.ai/research/flux4d} \\
			\bottomrule
		\end{tabular}
	}
	\vspace{0.05in}
	\caption{Summary of the licenses of assets.}
	\label{tab:license}
	\vspace{-0.2in}
\end{table}


\end{document}